\documentclass[10pt,twocolumn,letterpaper]{article}

\usepackage[pagenumbers]{cvpr}

\ifdefined\pdfsuppressptexinfo\pdfsuppressptexinfo=-1\fi

\usepackage{multirow}
\usepackage{tabularx}
\usepackage{stfloats}

\makeatletter\def\NAT@cmprs{\z@}\makeatother

\definecolor{cvprblue}{rgb}{0.21,0.49,0.74}
\usepackage[pagebackref,breaklinks,colorlinks,allcolors=cvprblue]{hyperref}
\hypersetup{
  pdftitle={Resolving Set-Valued 3D Visual Grounding in 2D with One Vision-Language Model Call},
  pdfauthor={Yatharth Agarwal, Vijay Raghunathan}
}

\AddToHook{para/begin}{\looseness=-1}

\title{Resolving Set-Valued 3D Visual Grounding in 2D\\with One Vision-Language Model Call}

\author{Yatharth Agarwal \qquad Vijay Raghunathan\\
School of Electrical and Computer Engineering, Purdue University, West Lafayette, IN, USA\\
{\tt\small agarw414@purdue.edu \qquad vr@purdue.edu}}

\begin{document}

\maketitle
\begin{NoHyper}\renewcommand{\thefootnote}{}\footnotetext{This work was supported in part by CoCoSys and CogniSense, two of the seven centers in JUMP 2.0, a Semiconductor Research Corporation (SRC) program sponsored by DARPA.}\end{NoHyper}

\begin{abstract}
Name-free 3D visual grounding identifies objects from descriptions of their function, spatial relations, or viewpoint without explicitly naming their categories. Unlike conventional single-object grounding, a description may refer either to all instances of a kind or to specific instances among others of the same kind. Most existing methods predict a single object and rely on scarce 3D--language supervision. We show that set-valued grounding can instead be resolved in 2D, without learning in 3D. Our framework uses a single call to a LoRA-adapted vision-language model to produce a structured grounding record containing free-text object names, a selection mode (one instance, several specific instances, or all instances of the named kinds), and image points identifying the intended instances. The model learns from image-space targets derived from 3D annotations, without a 3D loss or access to the scene's category list. A frozen video segmenter, SAM3, tracks the named objects across views, while fixed multi-view geometry lifts their masks onto the scene mesh. The predicted mode and points then determine the final set of instances. On SURPRISE3D, our framework achieves $36.85$ A25, $22.85$ A50, and $23.80$ mIoU, establishing the highest reported results across all three metrics and exceeding the best published A25 by $12.87$ points. It also outperforms an end-to-end baseline using the same two models by $7.98$ A25 points. An oracle analysis identifies 2D segmentation as the dominant remaining bottleneck and shows that, given correct upstream predictions and masks, the fixed 3D stage recovers almost every target. Code is available at \url{https://github.com/yathAg/set-valued-3dvg}.
\end{abstract}

\section{Introduction}
\label{sec:intro}

3D visual grounding asks which physical objects in a scene a description refers to. It is hardest when the description does not name them, as in ``the thing you use to staple papers.'' The answer then depends on linking function, spatial relations, or a viewpoint to particular instances rather than on recognizing a category.

\begin{figure}[t]
  \centering
  \includegraphics[width=\linewidth]{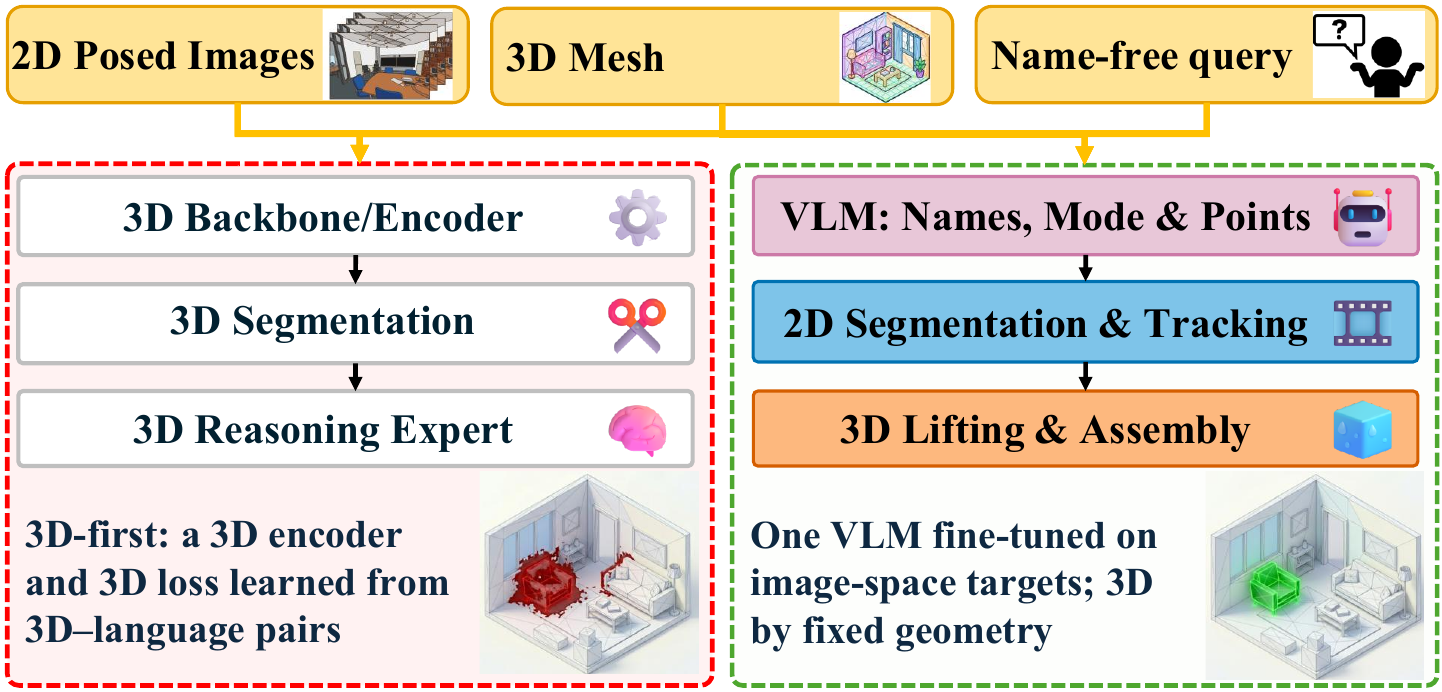}
  \caption{ \textbf{3D-first and 2D-first grounding.} 3D-first methods (left) learn from 3D--language pairs. Our approach (right) trains only a VLM on image-space targets; a frozen segmenter and fixed geometry lift its names, mode, and points into 3D.}
  \label{fig:teaser}
\end{figure}

Such a description can define its referents by kind (``the things you would sit on while eating'' means every chair at the table) or enumerate them (``the lamp you would switch on to read in bed'' means one lamp among several). Most 3D grounding methods return a single object per query~\cite{scanrefer,tgnn,eda,3dvista,chatscene}, a convention inherited from benchmarks whose descriptions single out a unique referent~\cite{scanrefer,referit3d}. Such an output cannot represent an answer defined by kind. Returning every instance of the named category instead returns every lamp in the room for a query about the reading lamp. A grounding output must therefore name the kinds of objects meant and, for an enumeration, say which instances.

Neither decision has to be learned in 3D. Methods that learn grounding over point clouds, voxels, or 3D proposals~\cite{scanrefer,referit3d,embodiedscan,3dvista} train 3D encoders or objectives on paired 3D and language data, far scarcer than the image and text data that pretrain vision-language models. Promptable segmenters track instance masks from point, box, or text prompts across changes in viewpoint~\cite{sam,sam2,sam3}, and when the capture is calibrated, carrying a 2D decision into 3D requires no learning. Recent zero-shot systems lift promptable masks in this way~\cite{z3d,tab,zerosplat}, but they select a single object or return all objects in the named categories. We keep the 3D stage free of learning. The only component we train is a vision-language model (VLM) that reads images and text, using image-space targets derived from 3D annotations. We ask what this model should decide for fixed geometry to answer descriptions by kind and by enumeration alike.

Concretely, our system splits grounding into three decisions, each made from the evidence it needs (\cref{fig:teaser}). \emph{What} the description refers to is a recognition decision: the vision-language model reads the query and views of the scene and names the objects in free text. \emph{Which} instances are meant is decided in the same call: the model states whether the answer is a single instance, several particular instances, or every instance of the named kinds, and, when it enumerates, points to each. \emph{Where} the instances lie is left to perception and geometry. A frozen video segmenter tracks each name throughout the capture. Calibrated cameras project the masks onto the scene mesh, and the points, cast through the same cameras, select among the lifted instances. The design requires calibrated views and a scene mesh, and we evaluate it on SURPRISE3D~\cite{surprise3d}. We make three contributions:

\begin{itemize}
    \item \textbf{A query interface that says what, how many, and which.}
    The model returns object names, a mode (\textsc{one}, \textsc{some}, or \textsc{all}), and one image point per intended instance, so that the answer can be either every instance of a kind or the particular instances the points mark. Under the official protocol, pooled over all queries, the system reaches $36.85$ A25, $22.85$ A50, and $23.80$ mIoU, the highest reported values for all three.

    \item \textbf{Exposure-normalized lifting of tracked names.}
    The lifting has no learned parameters: it pools each track's votes over geometric superpoints and normalizes them by each patch's exposure, the number of frames into which it projects. Pooling whole tracks gives more precise overlap than voting per vertex or lifting a single view.

    \item \textbf{An oracle decomposition of the remaining error.}
    Providing the correct output for each stage in turn locates the remaining error. 2D segmentation holds the largest share of the A25 gap, $44.10\%$, and it remains the largest when the shares are averaged over all stage orders, with naming second. Correct points would close another $5.67\%$.
\end{itemize}

\section{Background and Related Work}\label{sec:background}

\subsection{Datasets and Benchmarks}
ScanNet~\cite{scannet} and Matterport3D~\cite{matterport3d} reconstruct indoor meshes from RGB-D captures, and ScanNet++~\cite{scannetpp} reconstructs them from laser scans registered with DSLR images, which fixes the camera-to-mesh registration that projection requires. Grounding benchmarks pose their queries on these reconstructions, and many are name-anchored: target nouns are frequent in free-form descriptions, and the templates of Sr3D (in ReferIt3D~\cite{referit3d}) and EmbodiedScan~\cite{embodiedscan} state the target class, which enables a lookup shortcut. SURPRISE3D~\cite{surprise3d} removes this shortcut with queries that omit the target name, annotates every valid target instance, and scores a prediction against their union. Multi3DRefer~\cite{multi3drefer} and 3D-GRES~\cite{3dgres} ground zero, one, or several referents of ScanRefer descriptions, which name the target category, and Instruct3D~\cite{segpoint} pairs implicit instructions on ScanNet++ with zero, one, or several targets. SURPRISE3D poses name-free, multi-target queries at scale, so a system has to infer what to retrieve and which instances are meant.

\subsection{Prior Approaches}
Most grounding methods learn over 3D representations. Specialist models fuse language with 3D proposals~\cite{scanrefer,eda,tgnn} or, like 3D-VisTA~\cite{3dvista}, pretrain on 3D-text data, and Intent3D~\cite{intent3d} detects the objects that serve a stated intention. LLM-centric methods such as ChatScene~\cite{chatscene} couple language reasoning to learned 3D representations~\cite{video3dllm,scanreason}, and Reason3D~\cite{reason3d} and others~\cite{segpoint} carry reasoning segmentation~\cite{lisa} into 3D. MLLM-For3D~\cite{mlllmfor3d} transfers 2D multimodal supervision to a 3D model.

Open-vocabulary scene understanding lifts 2D models instead. CLIP-aligned features are distilled into 3D points~\cite{openscene}, 3D instance proposals are classified from their 2D views~\cite{openmask3d}, 2D masks are merged over superpoints or mask graphs without training~\cite{sai3d,open3dis,maskclustering}, and class-agnostic masks are tracked with SAM2~\cite{any3dis,sam2object}. These build instances or features independently of any query.

Zero-shot methods build on language models. A language model calls open-vocabulary 3D tools or detectors~\cite{llmgrounder,zsvg3d}, or a vision-language model selects a pre-existing 3D object from rendered views, images, scene graphs~\cite{seeground,vog,spazer}, or image sequences~\cite{vlmgrounder}.

Closest to our pipeline, recent zero-shot systems lift SAM3~\cite{sam3} masks with multi-view geometry. They select among 3D instance proposals~\cite{z3d}, have a VLM agent track the target through RGB-D frames~\cite{tab}, or vote the masks of Qwen3-VL-extracted labels onto 3D Gaussians and return zero, one, or several targets~\cite{zerosplat}. Other systems lift 2D masks~\cite{fun3du,opentrack3d} for the functional queries of SceneFun3D~\cite{scenefun3d}, which do not name the object, or learn text-prompted tracking with geometric memory, partly from SURPRISE3D queries~\cite{g2tam}. For video, Sa2VA~\cite{sa2va} prompts SAM2 or SAM3 with a multimodal LLM's segmentation token to track the referred object. Lifted with our operator, it provides an end-to-end baseline using the same two models as our system.

Our system differs from these approaches in three ways. First, it determines the answer set in 2D: one VLM call names the kinds, states the mode, and points to the intended instances so that the answer can be every instance of a kind or particular instances. Most zero-shot systems return one object per query, Gaussian voting returns the union over its labels~\cite{zerosplat}, and the multi-target methods~\cite{multi3drefer,3dgres,intent3d,segpoint} decide the set with a learned 3D model. Vision-language models have been trained to point within one image~\cite{molmo,robopoint}. Our points can refer to any context frame and are projected onto the mesh. With the same two models, this interface outperforms Sa2VA's end-to-end coupling on all three metrics (\cref{sec:refmesh_results}). Second, the 3D stage has no learned parameters, as in these lifting systems. Each SAM3 track is lifted by exposure-normalized superpoint pooling rather than by selecting among 3D proposals, voting per Gaussian, or clustering masks across views (\cref{sec:lifting_ablation}). Third, none of these lifting systems reports results under the official SURPRISE3D protocol. Under that protocol, our system reaches the highest reported A25, A50, and mIoU (\cref{sec:refmesh_results}).

\begin{figure*}[t]
    \centering
    \includegraphics[width=\linewidth]{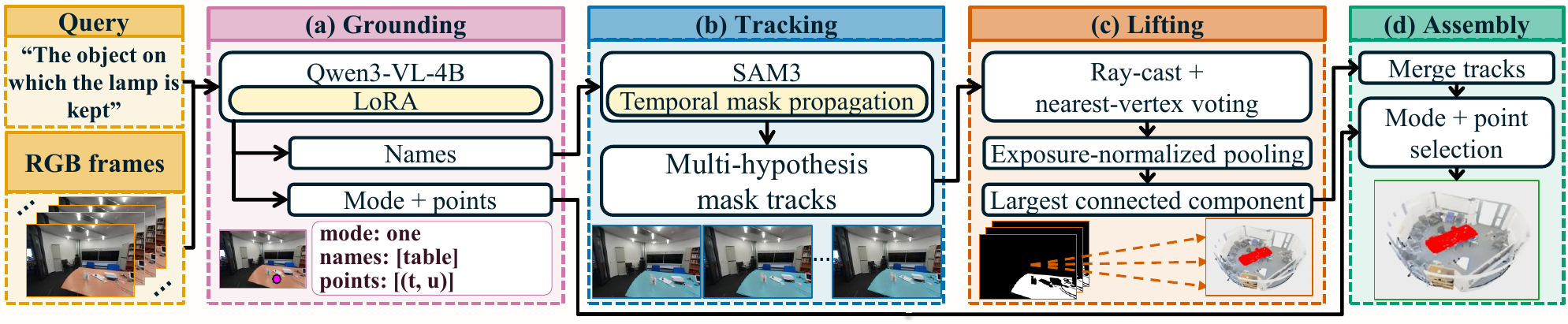}
    \caption{ \textbf{Pipeline overview.} (a) \emph{Grounding:} a LoRA-tuned Qwen3-VL-4B maps the query and 16 context frames to names, a mode, and a point per intended instance. (b) \emph{Tracking:} SAM3 tracks each name with several hypotheses. (c) \emph{Lifting:} ray-cast voting, exposure-normalized pooling, and component cleanup map each track onto the mesh. (d) \emph{Assembly:} the mode and points choose among the merged tracks.}
    \label{fig:pipeline}
\end{figure*}

\section{Methodology}\label{sec:methodology}

\subsection{Problem Formulation}\label{sec:formulation}
A scene is captured by calibrated RGB frames $\{(I_t,K_t,R_t,\mathbf c_t)\}_{t=1}^{T}$ in capture order, where $I_t$ is an undistorted image with pinhole intrinsics $K_t$, and $R_t$ and $\mathbf c_t$ are the camera's orientation and center in the world frame. The geometry is a triangle mesh in metric units with vertex set $V$, which a purely geometric over-segmentation~\cite{felzenszwalb2004} divides into \emph{superpoints}: small, geometrically homogeneous surface patches. Lifting and point selection use the same ray-casting operation. Pixel $\mathbf u$ of frame $t$ defines the ray from $\mathbf c_t$ along $R_tK_t^{-1}[\mathbf u;1]$, whose first intersection with the mesh we call $\mathbf x_t(\mathbf u)$, and $h_t(\mathbf u)\in V$ is the vertex of the hit face barycentrically nearest to it (Open3D ray casting~\cite{open3d}). A ray that misses the mesh has neither a hit point nor a hit vertex.

The scene contains object instances, each a set of mesh vertices. A name-free query $q$ refers to a nonempty set $\mathcal O_q$ of them, and the task is to predict the vertices $\hat Y\subseteq V$ that they cover. The categories of $\mathcal O_q$ are those of its instances. If $\mathcal O_q$ contains every instance of these categories in the scene, the query defines its referents \emph{by kind}, and the category names determine $\mathcal O_q$. Otherwise, it defines them \emph{by enumeration}. The names then determine only a superset of $\mathcal O_q$, so the answer must also identify the intended instances.

We answer each query in one pass:
\begin{equation}\label{eq:pipeline}
  \begin{aligned}
    &(\hat{\mathcal L},\hat m,\hat{\mathcal P})=\Phi_\theta\big(q,\{I_t\}_{t\in\mathcal C}\big),\\
    &\hat Y=\textsc{Assemble}\big(\{\textsc{Lift}(\mathcal M)\}_{\mathcal M\in\textsc{Track}(\ell),\,\ell\in\hat{\mathcal L}},\,\hat m,\,\hat{\mathcal P}\big).
  \end{aligned}
\end{equation}
A vision-language model $\Phi_\theta$ reads $q$ with the context frames $\mathcal C\subseteq\{1,\dots,T\}$ and emits a \emph{grounding record} with three parts: a set of object names $\hat{\mathcal L}$; a mode $\hat m\in\{\textsc{one},\textsc{some},\textsc{all}\}$, which states whether the answer is one instance, several particular instances, or every instance of the named kinds; and a set of points $\hat{\mathcal P}$, one per intended instance, each a pixel $\mathbf u$ in a context frame $t\in\mathcal C$, with $\hat{\mathcal P}$ empty under \textsc{all}. $\textsc{Track}$ follows a name through the capture as mask tracks $\mathcal M$, and $\textsc{Lift}$ maps each to an accepted vertex set and its largest connected component. $\textsc{Assemble}$ merges the lifted tracks into the query's candidate instances and composes the answer from them as the mode and the points direct (\cref{fig:pipeline}). The vision-language model therefore decides which instances a description refers to, and it does so in image space. The cameras carry that decision into 3D. The segmenter is frozen, and the 3D stages are fixed geometry, so $\theta$ holds the only trained parameters.

\subsection{Grounding}\label{sec:grounding}
The context frames are the same in training and at inference: $|\mathcal C|$ frames sampled uniformly over the capture in capture order, so that they cover the scene rather than any particular object and never depend on the answer. $\Phi_\theta$ writes the record in one forward pass, as a short JSON object (\cref{sec:supp:grounding_impl}). Its names are free text: the model is not given the scene's list of annotated categories, and its names go to the segmenter as written, without being matched to any vocabulary. In practice, most are training labels (\cref{sec:supp:names}).

Names and points serve complementary roles. A point identifies an instance in one context frame, and a name prompts tracking through the capture. Naming also supports sets defined by kind, including instances absent from the context frames.

We fine-tune $\Phi_\theta$ with LoRA adapters~\cite{lora} on the SURPRISE3D training queries, deriving each query's targets from its annotated instances. The names are the category names of $\mathcal O_q$. The mode is \textsc{one} if $|\mathcal O_q|=1$. For multiple targets, it is \textsc{all} if $\mathcal O_q$ contains every instance of its categories in the scene, and \textsc{some} otherwise. Each target instance receives a point in the frame where it is most clearly visible. Casting a regular grid of pixels of a context frame through $h_t$ and looking up the annotated instance of each hit vertex gives an instance image, in which the first hit resolves occlusion. In each frame where the instance is visible, we take the pixel of its visible region farthest from the region's boundary (counting the image border as the boundary), and we keep the frame where this clearance is largest. An instance with less than $8$ pixels of clearance in every context frame gets no point. The 3D annotations thus reach the model only through these image-space targets, and no 3D loss is used.

\subsection{Tracking}\label{sec:tracking}
The names specify which categories to retrieve, but not where their instances are. We retrieve them in 2D with a text-promptable segmenter, using each name to detect instances of that category. Tracking matters as much as detection: following an instance through the capture gives it a single identity across many views, so its evidence can be pooled across all of them when it is lifted onto the mesh. We therefore prompt SAM3~\cite{sam3}, a promptable video segmenter, with each predicted name as text and track it through the capture. A track depends only on the scene and the name, so it is computed once and shared by every query that predicts that name.

Seed selection tests whether a detection can be tracked beyond its initial view. A trackability probe prompts SAM3 on candidate frames evenly spaced across the capture, so that an object that comes into view late still has a frame to seed from. It propagates each detection over a small forward window and seeds from the frame whose detection stays tracked longest, breaking ties by mask area and then by the prompt's detection score. The seed is propagated forward and backward through the whole sequence, and multi-hypothesis propagation keeps a fixed number of the seed frame's highest-scoring tracks. Hence, a category with several instances yields several tracks.

\subsection{Lifting}\label{sec:projection}
$\textsc{Lift}$ maps a mask track $\mathcal M=\{(M_t,p_t)\}$, with mask $M_t$ and confidence $p_t$, to a vertex set. Only the track's \emph{retained} frames vote: those whose mask covers at least a minimum area. Each mask is eroded by one pixel, to $M_t^{\ominus}$, so that its boundary does not vote, and each remaining pixel votes for the vertex its ray hits. Voting for one vertex rather than all three vertices of the hit face limits label spread across the face. Over the retained frames, each vertex accumulates $s(v)=\sum_t p_t\,\mathbf 1[v\in h_t(M_t^{\ominus})]$, where $h_t$ of a mask is the set of vertices its pixels hit, so a frame votes for a vertex at most once.

Per-vertex votes can fragment an object's surface: each mask covers only the part of the object visible in that frame, and its boundary pixels land on neighboring surfaces. We therefore decide at the level of surface patches rather than vertices, accepting or rejecting each superpoint as a whole~\cite{spg,spt}. For a superpoint $g$ with vertex set $V_g$, let its \emph{exposure} $E(g)$ count the retained frames into which $g$'s centroid projects, in front of the camera and inside the image, occluded or not. We accept $g$ by \emph{weighted superpoint pooling}, a consensus normalized by exposure, with threshold $\tau_w$:
\begin{equation}\label{eq:accept}
  \mathrm{accept}(g)\iff E(g)\ge1\ \wedge\ \frac{\sum_{v\in V_g} s(v)}{|V_g|\,E(g)}\ge\tau_w .
\end{equation}
Normalizing by exposure measures a patch's votes against its opportunity to be voted on: a patch that projects into many frames yet is voted on in few is most likely an adjacent surface catching boundary pixels. Pooling fills in partially voted surfaces, and normalization keeps the fill from spreading to neighbors. Finally, each lifted track also keeps the largest connected component of its accepted set on the mesh. This cleanup removes disconnected regions, including islands formed by stray votes.

\subsection{Assembly}\label{sec:assembly}
Different hypotheses of one name, or tracks of different names, often describe the same object, so $\textsc{Assemble}$ first merges the query's lifted tracks into candidate instances $\mathcal I$. A candidate $b\in\mathcal I$ carries the union of its members' accepted sets, $V_b$, and the union of their components, $\bar V_b\subseteq V_b$. $\textsc{Assemble}$ visits the tracks in decreasing order of component size and merges each into the first candidate whose $\bar V_b$ overlaps with its component at a vertex IoU of at least $0.30$. Otherwise, the track starts a new candidate.

The answer is a union of candidates, and the mode decides how they are chosen. Under \textsc{one} and \textsc{some}, each point $(t,\mathbf u)\in\hat{\mathcal P}$ is cast onto the mesh through the camera of its frame, using the lifting operator. This gives the hit vertex $v=h_t(\mathbf u)$ and the hit point $\mathbf x=\mathbf x_t(\mathbf u)$. With $b$ ranging over $\mathcal I$, and $\varnothing$ when the ray misses the mesh or no candidate qualifies, the point selects the candidate
\begin{equation}\label{eq:select}
  \beta(t,\mathbf u)=
  \begin{cases}
    \operatorname*{arg\,min}\limits_{b:\,v\in V_b}\,(\mathbf 1[v\notin\bar V_b],|V_b|), & v\in\bigcup_{b}V_b,\\[4pt]
    \operatorname*{arg\,min}\limits_{b:\,d(\mathbf x,V_b)\le r}\,d(\mathbf x,V_b), & \text{otherwise},
  \end{cases}
\end{equation}
where $d$ is the distance from $\mathbf x$ to the nearest vertex of a set. The first minimum is lexicographic: among the candidates that contain the hit vertex, one whose component also contains it is preferred, followed by the smallest, most specific candidate. The second case recovers a point that lands just beside a thin object, within a radius $r$ of a candidate. With $\hat{\mathcal B}=\{\beta(t,\mathbf u):(t,\mathbf u)\in\hat{\mathcal P}\}\setminus\{\varnothing\}$ the candidates the points select, the predicted vertex set is
\begin{equation}\label{eq:assemble}
  \hat Y=
  \begin{cases}
    \bigcup_{b\in\hat{\mathcal B}}\bar V_b, & \hat m\neq\textsc{all},\ \hat{\mathcal B}\neq\varnothing,\\[3pt]
    \bar V_{b^\star}, & \hat m=\textsc{one},\ \hat{\mathcal B}=\varnothing,\\[3pt]
    \bigcup_{b\in\mathcal I}V_b, & \text{otherwise},
  \end{cases}
\end{equation}
where $b^\star=\operatorname{arg\,max}_{b\in\mathcal I}|\bar V_b|$ is the largest candidate. An answer by kind skips component cleanup because it can contain disconnected objects. If no point selects a candidate, \textsc{one} returns the largest candidate and \textsc{some} returns every candidate. If $\mathcal I$ is empty, no instance of the predicted names was recovered, and $\hat Y=\varnothing$.

\section{Experimental Setup}\label{sec:eval}

\subsection{Benchmark and Metrics}\label{sec:metrics}
We evaluate on SURPRISE3D~\cite{surprise3d}, whose queries describe objects in ScanNet++ scenes~\cite{scannetpp} by their function, spatial relations, or a viewpoint, without naming them. Its six query types form two groups: knowledge reasoning (Common-sense, Human Intention) and spatial reasoning (Narrative Perspective, Parametric Perspective, Relative Position, Absolute Distance). We report on its validation split ($10{,}198$ queries, $49$ scenes), the only annotated evaluation split.

We follow the official protocol. A prediction is a vertex set on the mesh, scored by its IoU with the union of the query's valid target instances. A25 and A50 are the fractions of queries with IoU above $0.25$ and $0.50$, and mIoU is the mean IoU. Overall pools all queries, as the official evaluator does. Baseline scores are quoted as published.

We compare with the official fine-tuned results that SURPRISE3D reports for five methods: MLLM-For3D~\cite{mlllmfor3d}, 3D-VisTA~\cite{3dvista}, Reason3D~\cite{reason3d}, Intent3D~\cite{intent3d}, and ChatScene~\cite{chatscene}. Like them, our grounding adapter is fine-tuned on the SURPRISE3D training queries. We also fine-tune Sa2VA~\cite{sa2va} on the same $50{,}000$ training queries as our adapter, with the union of the valid targets as each query's mask. Its training adds upstream co-training data and a loss on SAM3's object-presence score. Its frames, checkpoint, and lifting settings are chosen on our development split, and its masks are lifted with our operator (\cref{sec:supp:sa2va}).

\subsection{Implementation Details}

The adapter checkpoint, the segmenter, and the pipeline settings below are selected on a development set drawn from the training release: $40$ scenes ($8{,}250$ queries) that the adapter never trains on. We divide them into a \emph{search} split of $30$ scenes ($6{,}247$ queries) and a \emph{check} split of $10$ scenes ($2{,}003$ queries), balanced on query-type mix, multi-target rate, and queries per scene.

We fine-tune Qwen3-VL-4B-Instruct~\cite{qwen3vl} with LoRA of rank $32$ ($\alpha{=}64$, dropout $0.05$) on the attention and multilayer perceptron (MLP) projections. \Cref{sec:backbone_ablation} compares four other backbones. Training omits queries with a target labeled only with the placeholder category ``object,'' which names no specific object. Training draws $50{,}000$ of the remaining $168{,}457$ training queries and runs $1{,}500$ steps at learning rate $2{\times}10^{-5}$, with $5\%$ warmup, a cosine schedule, effective batch size $16$, and weight decay $0.01$. The checkpoint at step $1{,}400$ is selected by label-set F1 (exact match against the target category names) on $400$ development queries. The segmenter, SAM3~\cite{sam3}, is used as released, without fine-tuning. \Cref{sec:supp:cost} gives the runtime of each stage.

The pipeline settings are searched one at a time on the search split, scored by the mean of A50 and mIoU (\cref{sec:supp:cv}). The default rule adopts a change when it raises that score by at least $0.15$ with a scene-level bootstrap probability of improvement of at least $0.90$, and every adopted change is rescored on the check split, where none reduces the score by $0.30$ or more. The chosen settings use $|\mathcal C|{=}16$ context frames (\cref{sec:grounding}) and $6$ tracks per name (\cref{sec:tracking}). Lifting uses a minimum mask area of $250$ pixels, $\tau_w{=}0.05$, and connected-component cleanup (\cref{sec:projection}). Assembly uses a merge IoU of $0.30$ and a point radius of $r{=}0.10$\,m (\cref{sec:assembly}). The number of candidate frames, $48$, is set on three development scenes, where the share of (scene, name) pairs that find a seed levels off. Pointing and the minimum mask area are retained as exceptions to the score rule (\cref{sec:supp:cv}). The frozen system is then scored on the full validation split.

\begin{table*}[t]
\vspace{-0.5em}
\centering
\caption{\textbf{SURPRISE3D per-type and overall results (A25 / A50 / mIoU).}
The first five methods: official fine-tuned results, as published~\cite{surprise3d}. $^\dagger$Our run of Sa2VA~\cite{sa2va} on the same Qwen3-VL-4B and SAM3, fine-tuned on our training queries and lifted with our operator (\cref{sec:supp:sa2va}). Ours: our full pipeline, without the scene's category list and with context frames chosen without reference to the answer; $^\ddagger$the same pipeline with Qwen3.5-4B~\cite{qwen35} as the grounding model (\cref{sec:backbone_ablation}). Best per row in \textbf{bold}, second best \underline{underlined}; dashes mark unreported metrics.}
\vspace{-0.5em}
\label{tab:surprise3d}
\renewcommand{\arraystretch}{1.12}
\setlength{\tabcolsep}{6.5pt}
\resizebox{\textwidth}{!}{%
\begin{tabular}{l c c c c c c c c c}
\toprule
\multirow{2}{*}{Query type} & \multirow{2}{*}{Metric} & \multicolumn{8}{c}{Method} \\
\cmidrule(lr){3-10}
& & MLLM-For3D~\cite{mlllmfor3d} & 3D-VisTA~\cite{3dvista} & Reason3D~\cite{reason3d} & Intent3D~\cite{intent3d} & ChatScene~\cite{chatscene} & Sa2VA-FT$^\dagger$~\cite{sa2va} & Ours & Ours$^\ddagger$ \\
\midrule

\multicolumn{10}{c}{\textbf{\textit{Knowledge Reasoning}}} \\
\midrule

\multirow{3}{*}{Common-sense}
& A25  & 25.41 & 19.36 & 18.08 & 30.09 & 13.56 & 28.71 & \underline{37.44} & \textbf{39.20} \\
& A50  & \textbf{23.92} & \underline{19.36} & 8.97 & 15.22 & 4.37 & 12.15 & 16.53 & 17.98 \\
& mIoU & 19.40 & -- & 11.92 & -- & -- & 17.00 & \underline{22.53} & \textbf{23.25} \\
\midrule

\multirow{3}{*}{Human Intention}
& A25  & 28.42 & 22.36 & 17.98 & 31.16 & 13.80 & 29.37 & \underline{39.77} & \textbf{41.49} \\
& A50  & \textbf{24.51} & 22.36 & 10.81 & 18.08 & 4.70 & 15.67 & 21.25 & \underline{22.49} \\
& mIoU & 19.47 & -- & 11.98 & -- & -- & 17.64 & \underline{24.58} & \textbf{25.45} \\
\midrule

\multicolumn{10}{c}{\textbf{\textit{Spatial Reasoning}}} \\
\midrule

\multirow{3}{*}{Narrative Perspective}
& A25  & 22.38 & 25.77 & 11.30 & 24.91 & 13.98 & 28.78 & \underline{35.86} & \textbf{37.89} \\
& A50  & 20.40 & 25.77 & 7.71 & 15.58 & 4.28 & 16.37 & \underline{29.28} & \textbf{30.89} \\
& mIoU & 18.44 & -- & 9.03 & -- & -- & 17.58 & \underline{25.15} & \textbf{26.52} \\
\midrule

\multirow{3}{*}{Parametric Perspective}
& A25  & 10.04 & 3.87 & 11.52 & 12.57 & 4.58 & 29.67 & \underline{36.10} & \textbf{37.29} \\
& A50  & 9.33 & 3.87 & 7.59 & 6.13 & 2.36 & 16.68 & \underline{29.93} & \textbf{30.30} \\
& mIoU & 7.50 & -- & 8.85 & -- & -- & 17.77 & \underline{25.50} & \textbf{26.12} \\
\midrule

\multirow{3}{*}{Relative Position}
& A25  & 22.61 & 23.86 & 11.51 & 12.90 & 12.48 & 31.10 & \underline{36.03} & \textbf{37.95} \\
& A50  & 18.76 & 23.86 & 8.18 & 7.49 & 1.39 & 16.99 & \underline{28.08} & \textbf{29.18} \\
& mIoU & 14.70 & -- & 8.88 & -- & -- & 19.27 & \underline{24.69} & \textbf{25.63} \\
\midrule

\multirow{3}{*}{Absolute Distance}
& A25  & \textbf{25.30} & 18.92 & 12.80 & 5.75 & 7.42 & 21.45 & 24.18 & \underline{24.73} \\
& A50  & \textbf{20.37} & 18.92 & 4.45 & 1.86 & 3.71 & 7.64 & 18.91 & \underline{19.82} \\
& mIoU & \textbf{19.23} & -- & 8.16 & -- & -- & 11.80 & 16.25 & \underline{16.63} \\
\midrule

\multicolumn{10}{c}{\textbf{\textit{Overall Reasoning}}} \\
\midrule

\multirow{3}{*}{Overall}
& A25  & 22.36 & 18.34 & 16.14 & 23.98 & 11.58 & 28.87 & \underline{36.85} & \textbf{38.47} \\
& A50  & 19.55 & 18.34 & 9.06 & 13.10 & 3.99 & 14.60 & \underline{22.85} & \textbf{23.99} \\
& mIoU & 16.46 & -- & 11.00 & -- & -- & 17.28 & \underline{23.80} & \textbf{24.61} \\
\bottomrule
\end{tabular}%
}
\end{table*}

\section{Results}\label{sec:results}

\subsection{Main Results}\label{sec:refmesh_results}

\Cref{tab:surprise3d} compares the system with the published fine-tuned results on the SURPRISE3D validation split. Pooled over all $10{,}198$ queries, it achieves the highest reported scores on all three metrics: $12.87$ A25 above Intent3D~\cite{intent3d}, and $3.30$ A50 and $7.34$ mIoU above MLLM-For3D~\cite{mlllmfor3d}. With Qwen3.5-4B as the grounding model, it reaches $38.47$ A25, $23.99$ A50, and $24.61$ mIoU (\cref{sec:backbone_ablation}).

The system leads at A25 and mIoU on five of the six query types. At A50, it leads on Narrative Perspective, Parametric Perspective, and Relative Position, and trails MLLM-For3D and 3D-VisTA on Common-sense and Human Intention. Their queries describe an object by what it is for, which often fits several objects at once, and an answer clears IoU $0.50$ over the union of several instances only if it recovers most of them. Absolute Distance is the one type on which the system trails MLLM-For3D on all three metrics: its queries single out an instance by a metric distance, which the vision-language model must judge from the context frames alone, without depth or camera poses.

We also compare our system with an end-to-end baseline, Sa2VA~\cite{sa2va}, which uses the same two models without our interface: Qwen3-VL-4B emits a segmentation token whose hidden state prompts SAM3, with no names, mode, or points between them. It reaches $28.87$ A25, $14.60$ A50, and $17.28$ mIoU, above every published result at A25 and mIoU, and our system leads it by $7.98$ A25, $8.25$ A50, and $6.52$ mIoU, each with a paired scene-bootstrap $95\%$ interval above zero. Sa2VA falls behind mainly because it returns empty predictions: $30.57\%$ of its answers are empty, against $8.56\%$ of ours, although its nonempty answers are more precise.

\subsection{Qualitative Analysis}\label{sec:qualitative}

\begin{figure*}[t]
    \centering
    \includegraphics[width=0.95\linewidth]{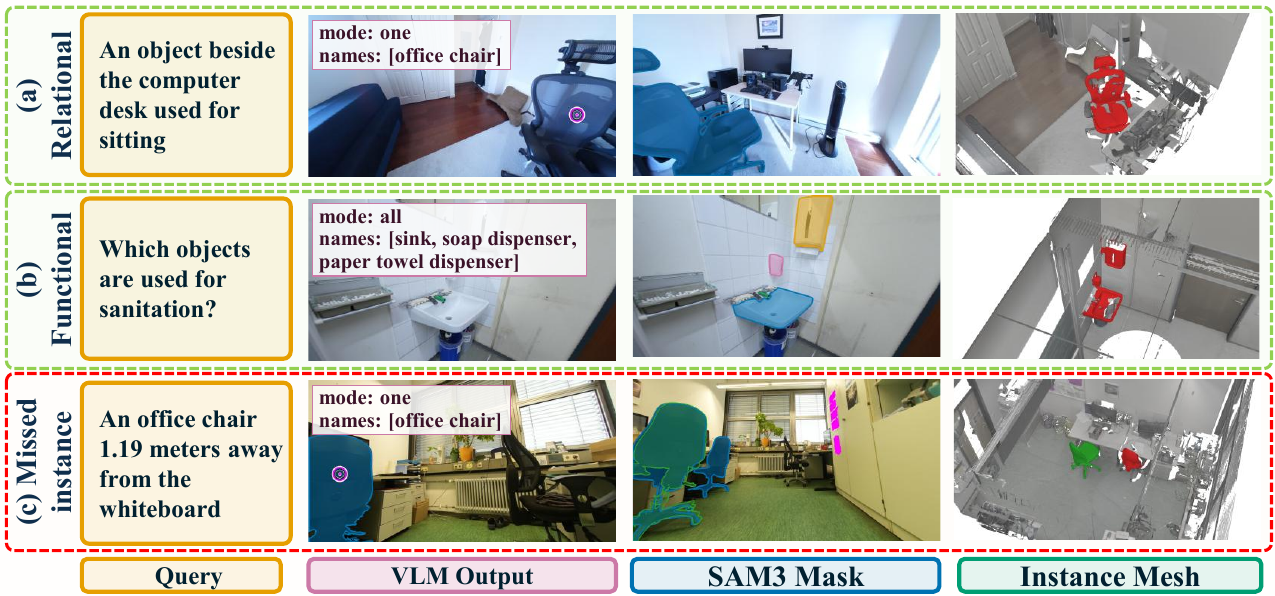}
    \caption{ \textbf{Qualitative results.} Columns: query; the VLM's record on a context frame, its point ringed in magenta; SAM3 masks of the answer's tracks; the answer on the mesh (red; ground truth green). \textbf{(a)} Relational: the chair is resolved from its relation to the desk. \textbf{(b)} Functional: no object is named; the VLM answers by kind under \textsc{all}. \textbf{(c)} Missed instance: name and mode are right, and SAM3 covers the target (green), but lifting keeps a neighboring chair, which the point selects; candidate recovery failed, not naming.}\label{fig:qualitative}
\end{figure*}

\Cref{fig:qualitative} traces three validation queries through the pipeline. In (a), the relational query is resolved through the chair's relation to the desk, and in (b), the functional query is answered without any object being named. In (c), the name and mode are correct, but no recovered candidate overlaps the referred chair at IoU $0.25$, so the point selects another chair. The failure lies in candidate recovery (\cref{sec:error_decomposition}), not in naming.

\subsection{Where the Remaining Error Lies}\label{sec:error_decomposition}

Most of the remaining error lies in 2D. To find the stage that limits the system, and thus where improvements could have the greatest effect, we give the system one more stage's correct output at a time, in pipeline order, and measure how much of the gap to a perfect prediction each such step closes (\cref{tab:oracle_ladder}). The correct names are those of the valid targets, and the correct mode and points are the training targets of \cref{sec:grounding}. Selection picks, from the tracked instances, the subset that best overlaps the targets, and 2D segmentation lifts ground-truth masks with the same operator. These are diagnostic oracles, not deployable variants. Each step retains the preceding corrections, so its share is conditional on their order.

The first three steps correct the grounding record, and the fourth the choice among the tracked instances. At A25, the correct names close $16.12\%$ of the gap. The correct mode closes only $0.06\%$, because most mode errors on this benchmark do not change the answer set. Most of its errors answer \textsc{all} for a target that is the only instance of its category, where both modes mean the same object, and most of the rest fall on the $357$ \textsc{some} queries, $3.50\%$ of the split (\cref{sec:supp:modes}). The mode itself is needed (\cref{sec:interface_ablation}). The correct points then close $5.67\%$, an estimate of pointing headroom, since these are the training-target points rather than predictions, and oracle selection closes $31.38\%$ by searching the scene-wide pool, including tracks under names predicted by other queries (\cref{sec:supp:ladder}).

\begin{table}[ht]
\vspace{-0.5em}

\centering
\caption{\textbf{Where the remaining error lies.} Each row gives the system one more stage's correct output, keeping those above; a share is of the gap to a perfect prediction and is conditional on the rows above. Points: the training targets (\cref{sec:grounding}). Selection: the best subset of the instances tracked under predicted or correct names, searched greedily (a lower bound). 2D segmentation lifts ground-truth masks. Shares are computed before rounding; largest share in bold.}
\label{tab:oracle_ladder}
\setlength{\tabcolsep}{4pt}

\begin{tabularx}{\linewidth}{@{}Xcc@{}}
\toprule
 & & Share of gap \\
Oracle for & A25 / A50 / mIoU & A25 / A50 \\
\midrule
none (ours) & 36.85 / 22.85 / 23.80 & -- \\
+ names & 47.03 / 30.03 / 29.98 & 16.12 / \phantom{0}9.30 \\
+ mode & 47.07 / 30.24 / 30.04 & \phantom{0}0.06 / \phantom{0}0.28 \\
+ points & 50.65 / 32.86 / 32.37 & \phantom{0}5.67 / \phantom{0}3.39 \\
+ selection & 70.46 / 50.82 / 46.22 & 31.38 / 23.28 \\
+ 2D segmentation & 98.31 / 90.84 / 76.08 & \textbf{44.10} / \textbf{51.87} \\
+ lifting & 100 / 100 / 100 & \phantom{0}2.67 / 11.87 \\
\bottomrule
\end{tabularx}
\end{table}

The last two steps correct perception and geometry. Lifting ground-truth masks raises A25 to $98.31$, so 2D segmentation closes $44.10\%$ of the gap, the largest share, and lifting accounts for the remaining $2.67\%$. At A50, lifting holds $11.87\%$, reflecting incomplete surface coverage. The order of the steps does not change this ranking: averaged over all orders (Shapley values, \cref{sec:supp:attribution}), 2D segmentation still holds the largest share, $48.09\%$, followed by naming. Improving the system therefore calls first for better 2D segmentation and then for better naming. Given correct masks, the fixed 3D stage places almost every object.

For $3.30\%$ of all queries, the grounding stage names a valid target, yet no candidate is recovered. For another $8.68\%$, candidates are recovered, yet none that selection searches would score above IoU $0.25$.

The query types fail in different ways. Common-sense and Human Intention predict extra category names on $24.71\%$ and $16.43\%$ of queries (at most $0.27\%$ elsewhere), and the correct names raise their A25 by $16.74$ and $12.05$. Exact matching understates the utility of predicted names: of the $42.45\%$ of queries without a valid name, $38.81\%$ still overlap a target, and $1{,}006$ clear IoU $0.25$.

\section{Ablation Studies}\label{sec:ablations}

Each study changes one component and scores the same validation queries, yielding paired differences.

\subsection{Grounding Model}\label{sec:backbone_ablation}

The grounding model is the only trained component, so we test the design across backbones. We fine-tune four other vision-language models (Qwen3-VL-2B and Qwen3-VL-8B~\cite{qwen3vl}, InternVL3.5-4B~\cite{internvl35}, and Qwen3.5-4B~\cite{qwen35}) on the targets of \cref{sec:grounding} with the recipe and checkpoint rule of \cref{sec:eval}, and run each through the unchanged pipeline (\cref{tab:backbones}; per-type results and training details in \cref{sec:supp:backbones}). With every one of them, the system stays above every published result on all three metrics (\cref{tab:surprise3d}). Qwen3.5-4B, the strongest, adds $1.62$ A25 and $1.15$ A50 over Qwen3-VL-4B, which in turn leads Qwen3-VL-2B and InternVL3.5-4B. These results show that changing the VLM can improve accuracy while the 3D stages remain fixed. \Cref{tab:surprise3d} gives per-type results with Qwen3.5-4B. We keep Qwen3-VL-4B for every other experiment because the released Sa2VA pairs it with SAM3 (\cref{sec:supp:sa2va}), so that the comparison of our interface with end-to-end coupling holds both models fixed.

\begin{table}[ht]
\vspace{-0.5em}
\centering
\caption{\textbf{Grounding model.} Every row is trained as in \cref{sec:grounding,sec:eval}, with the segmenter, lifting, and assembly unchanged. \emph{Unparsed}: outputs that do not parse (\%).}
\label{tab:backbones}
\setlength{\tabcolsep}{4pt}
\begin{tabularx}{\linewidth}{@{}Xcccc@{}}
\toprule
Grounding model & Unparsed & A25 & A50 & mIoU \\
\midrule
Qwen3-VL-2B & 0.59 & 35.67 & 21.96 & 22.93 \\
Qwen3-VL-4B (ours) & 0.28 & 36.85 & 22.85 & 23.80 \\
Qwen3-VL-8B & 0.16 & 37.58 & 23.67 & 24.38 \\
InternVL3.5-4B & 1.09 & 34.75 & 21.72 & 22.51 \\
Qwen3.5-4B & 0.30 & 38.47 & 23.99 & 24.61 \\
\bottomrule
\end{tabularx}
\end{table}

\subsection{Output Interface}\label{sec:interface_ablation}
Besides the names, the grounding record carries a mode and points. \Cref{tab:interface} tests what each contributes by changing only the assembly (\cref{eq:assemble}).

The mode lets one call answer both kinds of description. A fixed answer form trades off A25 against A50. Always returning the largest candidate scores $5.81$ A25 and $2.36$ A50 below ours. Always returning every candidate gains $0.86$ A25 but loses $2.29$ A50, because it answers single-target queries with extra instances: adding an extra instance of similar size to an otherwise correct target gives an IoU of about one-half, the A50 boundary. Ours is the only assembly that is close to the best on every metric.

\begin{table}[t]
\vspace{-0.5em}
\centering
\caption{\textbf{Output interface.} Every row uses the same predicted names, tracks, lifting, and scorer; only the assembly changes. With the points ignored, \textsc{one} returns the largest candidate, and \textsc{some} and \textsc{all} every candidate. Differences quoted in the text are computed before rounding. Best per metric in bold.}
\label{tab:interface}
\setlength{\tabcolsep}{5pt}
\begin{tabularx}{\linewidth}{@{}Xc@{}}
\toprule
Assembly & A25 / A50 / mIoU \\
\midrule
always \textsc{one}: largest candidate & 31.04 / 20.48 / 20.49 \\
mode, points ignored & 36.09 / 22.49 / 23.33 \\
mode and points (ours) & 36.85 / \textbf{22.85} / \textbf{23.80} \\
always \textsc{all}: every candidate & \textbf{37.71} / 20.55 / 23.70 \\
\bottomrule
\end{tabularx}
\end{table}

The points then choose among the instances of the named kinds. Given the mode, they add $0.76$ A25 over ignoring them, all of it on the four spatial types. The gain concentrates on the $2{,}520$ queries that single out one of several instances of a kind: there, the points add $2.82$ A25, and the mode and points lead always answering \textsc{all} by $8.49$ A50, both with $95\%$ intervals above zero (\cref{sec:supp:modes}). Overall, the gain is small and reverses on the development score, and an adapter trained without points ties with ours (\cref{sec:supp:pointing}). We keep them because only the points single out one instance of a kind.

\begin{table}[ht]
\vspace{-0.5em}
\centering
\caption{\textbf{Segmentation model.} Both rows use the same grounding predictions, seed search, lifting, and assembly. \emph{No track}: (scene, name) pairs the predictions ask for that have no track (\%). \emph{Recall}: target objects that a tracked instance of their category overlaps at IoU $0.25$, over the instances tracked for every scene category (\%).}
\label{tab:segmenter}
\setlength{\tabcolsep}{3pt}
\begin{tabularx}{\linewidth}{@{}Xccc@{}}
\toprule
Segmenter & No track & Recall & A25 / A50 / mIoU \\
\midrule
SAM3 (ours) & 26.86 & 32.32 & 36.85 / 22.85 / 23.80 \\
Grounded-SAM2 & 25.72 & 16.10 & 26.92 / 16.71 / 17.41 \\
\bottomrule
\end{tabularx}
\end{table}

\subsection{Segmentation Model}\label{sec:segmenter_ablation}

We test whether system accuracy follows the segmenter, which accounts for the largest share of the remaining error (\cref{tab:oracle_ladder}). We replace SAM3 with Grounded-SAM2~\cite{groundedsam}, the detector-plus-tracker composition that preceded it: Grounding DINO~\cite{groundingdino} detects boxes for the predicted name on a seed frame, and SAM2.1~\cite{sam2} tracks the boxed instances through the capture. Everything else is unchanged, with a box threshold of $0.50$ set on the three development scenes of \cref{sec:eval}. Grounded-SAM2 finds a track for slightly more of the (scene, name) pairs, yet recovers half as many target objects (\cref{tab:segmenter}), and A25 and A50 fall by $9.93$ and $6.14$, mostly on Human Intention and Common-sense. The loss lies in recovering instances from a name, not in the lifting, and rescaling $\tau_w$ to Grounding DINO's lower box scores does not narrow it (\cref{sec:supp:segmenter}). Grounded-SAM2 takes $0.63$\,min per (scene, name) pair, compared with SAM3's $4.10$\,min. A perfect-segmentation oracle reaches $48.99$ A25 and $37.43$ A50 (\cref{sec:supp:attribution}). This comparison identifies instance recovery as a priority for improving the system.

\subsection{Tracking and Lifting}\label{sec:tracking_ablation}\label{sec:lifting_ablation}

Lifting each track from only the frame where its mask is largest, instead of from all its frames, gives $31.62$ A25 and $17.09$ A50. Because pooling accepts entire superpoints, one view already covers the patches it touches and keeps most of the A25, but a quarter of the A50 is lost: aggregating the views of a track matters most for precise overlap.

We next replace the lifting acceptance rule. Keeping every vertex voted in at least three frames gives $33.37$ A25 and $17.15$ A50, and plain coverage over the same superpoints $34.78$ and $20.05$, both below the weighted rule (\cref{eq:accept}) at both thresholds. Exposure normalization rejects superpoints that project into many views but receive votes in few. Removing component cleanup raises A25 by $1.13$ and mIoU by $0.35$, while A50 ties. It was retained based on development-split performance. Applying the cleanup to answers by kind also lowers A25 by $1.40$ and A50 by $0.67$, since a group of objects is not a single connected piece.

\section{Conclusion}\label{sec:conclusion}
Our system grounds name-free descriptions by kind and by enumeration through VLM-predicted names, a mode, and image points, followed by fixed multi-view geometry. Trained only on image-space targets derived from 3D annotations, the VLM enables the highest reported A25, A50, and mIoU on SURPRISE3D. An end-to-end baseline using the same models and training queries trails by $7.98$ A25 and $8.25$ A50. Both sequential and order-averaged oracle analyses identify 2D segmentation as the largest remaining bottleneck. Because the 3D stage has no learned parameters, a stronger grounding model or segmenter can be swapped in without retraining it, and the ablations show that accuracy follows both (\cref{sec:backbone_ablation,sec:segmenter_ablation}).

\textbf{Limitations.} The grounding model recovers categories outside its training vocabulary less often (\cref{sec:supp:unseen}). \textsc{some} is rare in training and seldom predicted, though correct modes and points would raise A50 there (\cref{sec:supp:modes}). Without depth or camera poses, the model trails the best published Absolute Distance result. Tracking takes minutes per new (scene, name) pair but is shared across queries (\cref{sec:supp:cost}). The system requires calibrated camera poses and a reference mesh.

{
    \small
    \bibliographystyle{ieeenat_fullname}
    \bibliography{main}
}

\setcounter{table}{0}
\setcounter{figure}{0}
\renewcommand{\thetable}{S\arabic{table}}
\renewcommand{\thefigure}{S\arabic{figure}}
\def\theHtable{S\arabic{table}}
\def\theHfigure{S\arabic{figure}}

\twocolumn[\centering\Large\textbf{Appendix}\\\vspace{1.0em}]
\appendix

This appendix provides implementation details and additional analyses supporting the main text, following the order of its claims. \Cref{sec:supp:impl} describes grounding, tracking, and lifting, together with the runtime of each stage. \Cref{sec:supp:cv} explains how the pipeline settings and grounding adapter were selected on development scenes before evaluation on the validation split. \Cref{sec:supp:sa2va} describes the Sa2VA baseline and the checks on its fine-tuning.

The remaining appendices examine the system's performance in more detail. \Cref{sec:supp:errors} analyzes the remaining error through oracle corrections, order-free attribution, query-level failure classification, and near-miss names. \Cref{sec:supp:ablations} evaluates each field of the grounding output and presents the backbone and category-list studies. Finally, \cref{sec:supp:segmenter} describes the segmenter comparison, and \cref{sec:supp:gallery} presents additional qualitative results.

\section{Implementation Details}\label{sec:supp:impl}

This appendix describes the stages of \cref{sec:methodology} in detail to support reproduction. \Cref{sec:supp:grounding_impl} covers the grounding model's training data, targets, decoding, and prompt, while \cref{sec:supp:tracking_impl} explains how SAM3 is initialized and run. \Cref{sec:supp:lifting} describes the camera model, voting procedure, and acceptance rules used for lifting. The runtime of each stage is reported in \cref{sec:supp:cost}.

\subsection{Grounding}\label{sec:supp:grounding_impl}
\textbf{Training data and targets.}
The training release contains $170{,}318$ training and $8{,}250$ development rows, with one row per query. For each query, we sample $16$ context frames uniformly from the usable DSLR frames, including the first and last. A frame is usable if an undistorted image is available and the capture does not flag it as bad. Queries with a placeholder target (\cref{sec:eval}) are excluded from training and checkpoint selection ($1{,}861$ training and $131$ development queries). The adapter is trained using data parallelism on two H200 GPUs, with gradient accumulation over $8$ steps and an effective batch size of $16$.

Each row is converted into the target record. The names are the target categories, lowercased with whitespace collapsed. The mode rule of \cref{sec:grounding} yields $99{,}109$ \textsc{one}, $3{,}823$ \textsc{some}, and $67{,}386$ \textsc{all} targets. To construct the points, every fourth pixel along both axes of each context frame is cast through $h_t$ to build the instance image. Clearance is measured by the distance transform of a target's visible region in full-resolution pixels; ties between frames are resolved in favor of the larger region. Each point is represented as $[k,x,y]$ on the $0$--$1{,}000$ grid used by Qwen3-VL for relative image coordinates. Of the $119{,}662$ targets requiring points in the training rows, $117{,}120$ ($97.88\%$) have one.

\textbf{Inference.}
Decoding is greedy, with at most $256$ new tokens. The output is parsed as JSON. If this fails, parsing is attempted on the span from the first opening brace to the last closing brace. With this fallback, $29$ of the $10{,}181$ distinct validation grounding inputs ($0.28\%$) still fail to parse and yield empty predictions. Predicted names are lowercased and whitespace is collapsed; no other changes are made.

A point is retained only if its image index identifies a context frame and its $x$ and $y$ coordinates lie on the grid. Points are ignored under \textsc{all}. For context frame $k$ of size $W{\times}H$, a point $[k,x,y]$ is converted to the full-resolution pixel $(\mathrm{round}(xW/1000),\mathrm{round}(yH/1000))$ and clamped to the image bounds. It is then cast using the same ray caster as lifting (\cref{sec:supp:lifting}). For the radius test in \cref{eq:select}, a candidate with at least $10{,}000$ vertices in $V_b$ is subsampled by retaining every $\lfloor|V_b|/5{,}000\rfloor$-th vertex.

\textbf{Prompt.}
The model receives a fixed system instruction, verbatim:\par\smallskip
\noindent\colorbox{black!6}{\parbox{\dimexpr\linewidth-2\fboxsep\relax}{\footnotesize\ttfamily\raggedright\rightskip=0pt plus 6em\relax
You are a strict visual grounding assistant for indoor scenes. You are given several numbered images of one scene (image index starts at 0). Decide which objects in the scene satisfy the description, how many of them it refers to, and where they are. Return JSON only: \{"mode":"one", "some" or "all",\allowbreak"labels":["object\_name",...],\allowbreak"points":[[image\_index,x,y],...]\}. Use "one" when the description picks out a single object, "some" when it picks out several specific objects, and "all" when it asks for every object of the named kinds. For "one" and "some", give one point per object: the index of an image that shows it and a pixel on it, with x and y from 0 to 1000 across the image width and height; for "all", give no points. Name every kind of object that belongs to the answer with a short, lowercase object name. Do not output explanations.}}\par\smallskip
\noindent The user turn provides the $16$ context frames, each preceded by the text \texttt{Image\,$k$:} with $k$ from $0$ to $15$, followed by \texttt{QUESTION:\,$\langle$query$\rangle$} and a one-line reminder of the JSON format.

\subsection{Segmentation and Tracking}\label{sec:supp:tracking_impl}\label{sec:supp:efficiency}
SAM3 receives each predicted name as a text prompt; it does not receive the points. The trackability probe (\cref{sec:tracking}) evaluates $48$ candidate frames at an even stride over the sequence. For each candidate frame, it propagates the highest-scoring detection over the next $80$ frames. Propagation from the selected seed then covers the full sequence, retaining $6$ tracks per name. If the objects for a (scene, name) pair exceed GPU memory, tracking is limited to $24$ objects.

The validation queries predict $62.61$ distinct names per scene. Of the $3{,}068$ requested (scene, name) pairs, $824$ ($26.86\%$) yield no track, and $8.28\%$ of queries have no track for any predicted name. These empty tracks account for almost all candidate failures in \cref{sec:supp:taxonomy}. After merging, each query has an average of $2.21$ candidate instances, lifted from $2.35$ tracks.

\subsection{Lifting}\label{sec:supp:lifting}
\textbf{Camera and voting.}
The ScanNet++ DSLR calibration and per-frame poses come from the scene's COLMAP reconstruction, registered to the scan mesh at metric scale. Each fisheye frame is undistorted to a pinhole image using OpenCV's fisheye rectification. SAM3, ray casting, point casting, and the exposure test all use these undistorted frames. Open3D casts one ray per pixel of the eroded mask. Rays that miss the mesh are discarded, and each hit votes for the barycentrically nearest vertex of the intersected face. Superpoints are computed once per scene from the mesh alone, using the normal-based graph segmentation released with ScanNet (affinity threshold $0.01$, minimum segment size $20$ vertices).

Exposure does not include a visibility test. A frame counts toward a superpoint's exposure whenever its centroid projects inside the image and lies in front of the camera, even if another surface occludes it. Consequently, an object region that is occluded in many frames of its track requires stronger consensus to be accepted.

\textbf{Acceptance.}
The deployed weighted rule (\cref{eq:accept}) achieves the highest precision among the three rules in the lifting ablation (\cref{sec:lifting_ablation}). The coverage rule first computes the mean vote confidence at each vertex, $\bar p(v){=}s(v)/\max(n(v),1)$, where $n(v)$ is the number of frames that vote for $v$. It accepts a superpoint $g$ if this confidence, averaged over its vertices, is at least $\tau$ and its peak support $\max_{v\in V_g} n(v)$ is at least $n_{\min}$. The per-vertex rule retains every vertex with $n(v)\ge3$.

On the $3{,}766$ queries whose predicted name set equals the target set, weighted pooling achieves a precision of $0.50$, compared with $0.44$ for coverage pooling and $0.45$ for the per-vertex rule. Its recall equals that of coverage pooling ($0.39$), whereas the per-vertex rule achieves $0.34$. This combination gives weighted pooling the highest A50 of the three rules. Without connected-component cleanup, its precision falls to $0.48$ and its recall rises to $0.44$.

\begin{table}[t]
\vspace{-0.5em}
\centering
\caption{\textbf{Lifting settings}, fixed across all scenes. The three acceptance rules are evaluated in the lifting ablation (\cref{sec:lifting_ablation}); the weighted rule is deployed. Each rule retains the largest connected component of candidates selected by points and of the \textsc{one} fallback candidate (\cref{eq:assemble}).}
\label{tab:supp_params}
\setlength{\tabcolsep}{4pt}
\begin{tabularx}{\linewidth}{@{}lX@{}}
\toprule
Setting & Value \\
\midrule
vote target & nearest vertex of the hit face \\
mask erosion & $1$\,px \\
min.\ mask area & $250$\,px, before erosion \\
min.\ confidence & $0.18$ (never binds: SAM3 scores are $\ge 0.5$) \\
min.\ exposure & $1$ frame \\
merge (assembly) & vertex IoU $0.30$, within each query \\
point radius $r$ & $0.10$\,m \\
\midrule
acceptance: per vertex & $n(v)\ge3$ \\
acceptance: coverage & $\tau{=}0.30$, $n_{\min}{=}1$ \\
acceptance: weighted (ours) & $\tau_w{=}0.05$ \\
\bottomrule
\end{tabularx}
\end{table}

\subsection{Runtime}\label{sec:supp:cost}
Tracking dominates query runtime, but its cost is incurred only once per (scene, name) pair. On one H200 GPU, grounding takes $5.42$\,s per query, measured over $201$ queries with an average of $20.58$ generated tokens. The model is loaded once per process, which takes $30.58$\,s. Tracking takes $4.10$\,min per (scene, name) pair on average (median $2.29$\,min).

Each track is shared by all queries in the scene that predict its name. A query therefore takes $5.91$\,min when none of its predicted names ($1.42$ on average) has been tracked, and $5.43$\,s when all corresponding tracks are cached. Lifting takes $0.12$\,s per track. Assembly, including point casting, takes $7.79$\,ms per query on the CPU.

\section{Development-Scene Selection}\label{sec:supp:cv}

All settings were selected on development scenes from the training release before evaluation on the validation split. Selection followed a single score-based rule, with two deliberate exceptions: pointing and the minimum mask area. \Cref{tab:supp_search} lists all alternatives evaluated. On the search scenes, three choices change the score by more than one point: the number of tracks per name, the acceptance threshold $\tau_w$, and the pointing adapter. No other alternative changes it by more than $0.58$.

\textbf{Protocol.}
The $40$ development scenes, which are excluded from adapter training, are divided into $30$ search scenes and $10$ check scenes (\cref{sec:eval}). Starting from an initial configuration, the search varies one setting at a time in pipeline order. Each alternative is evaluated on the search scenes using $\frac12$(A50\,+\,mIoU), pooled over queries in the same way as the official Overall score. It replaces the current setting, or \emph{incumbent}, if it improves this score by at least $0.15$ and has a scene-bootstrap probability of improvement $P$ of at least $0.90$. A component is removed if its removal lowers the score by less than $0.05$. A correctness fix is adopted unless it significantly reduces the score. In total, $31$ tracking and lifting configurations were evaluated, with lifting replayed offline from stored votes. Every adopted change is subsequently evaluated on the check scenes.

\textbf{Pipeline settings.}
Among the pipeline settings, the number of tracks per name has the largest effect. Using a single track reduces the score by $1.55$ relative to the incumbent $3$ tracks. Both $6$ and $10$ tracks satisfy the adoption rule, with equal gains of $+0.23$, so $6$ is selected. Every alternative to the deployed threshold $\tau_w$ scores lower, by $0.59$ to $1.31$.

Using $16$ context frames improves the score by $0.55$ over $12$. The \emph{pose seed} prioritizes the frame nearest to the camera pose specified in the query. With $16$ frames, removing this seed improves the score by $0.04$, so it is removed. The minimum mask area is retained as an exception to the rule: removing it changes the score by only $+0.01$, within the removal margin. Among the remaining alternatives, only a correctness fix to the frame order is adopted. Scene-wide merging, \emph{discovered tracks} (additional objects that SAM3 detects during propagation beyond those in the seed frame), and changes to the merge IoU, mask erosion, or vote target either reduce the score or fail to satisfy the adoption rule.

\textbf{Grounding adapter ($^\dagger$ and $^\ddagger$ rows).}
The search used the \emph{names-and-flag variant} with the scene's category list in its prompt. This grounding model, which precedes the pointing adapter, outputs names and a \textsc{one}/\textsc{all} flag without points, and is trained on six frames per query in which the targets are visible (\cref{sec:supp:vocab}). After the search, an adapter of this variant trained without the placeholder category improves the score by $0.58$ and is adopted. In contrast, connected-component cleanup for answers by kind reduces the score by $0.25$ and is not adopted. The category list is omitted from the prompt by design (\cref{sec:supp:vocab}).

For the pointing adapter, the point radius and connected-component cleanup for enumerated answers are retained. The pointing adapter (\cref{sec:grounding}) scores $2.60$ higher than the names-and-flag variant without the category list on the search scenes, and $1.86$ higher on the check scenes.

\textbf{Pointing, kept against the score.}
A no-point control is trained on the same rows as the pointing adapter to output names and a \textsc{one}/\textsc{all} flag. It scores $0.47$ higher than the pointing adapter on the search scenes and $0.24$ higher on the check scenes, and ties with it on validation. We retain pointing because, without points, a description that singles out one of several instances of a category can only be answered by selecting the largest candidate. When a point determines the answer, it improves accuracy (\cref{sec:supp:pointing}).

\textbf{Check scenes.}
On the $10$ check scenes, no adopted change reduces the score by $0.30$ or more. Using $6$ tracks per name improves the score by $1.33$, whereas using $16$ frames and removing the pose seed reduce it by $0.10$ and $0.06$, respectively. Cleanup for answers by kind, which was rejected during the search, would reduce the check-scene score by $1.90$. Cleanup for enumerated answers is retained, although removing it improves the score on these scenes by $0.27$ ($P{=}0.85$).

\begin{table*}[tb]
\vspace{-0.5em}
\centering
\caption{\textbf{Alternatives evaluated in the development-scene search} ($30$ search scenes). $\Delta$: change relative to the incumbent at each step in $\frac12$(A50\,+\,mIoU), pooled over queries as in the official Overall score. $P$: scene-bootstrap probability that the change improves the score. Steps 1 to 5 and rows marked $^\dagger$ use the names-and-flag variant with the scene's category list (\cref{sec:supp:vocab}) and all $6{,}247$ search queries. Rows marked $^\dagger$ are evaluated after the search, in the listed order. Rows marked $^\ddagger$ are evaluated with the pointing adapter, in the listed order, on the $6{,}146$ search queries without a placeholder target.}
\label{tab:supp_search}
\footnotesize
\setlength{\tabcolsep}{6pt}
\begin{tabular}{@{}clccl@{}}
\toprule
Step & Alternative & $\Delta$ & $P$ & Decision \\
\midrule
1 & scene-wide merging (vs.\ per query) & $-0.54$ & $0.01$ & worse \\
2 & $1$ / $6$ / $10$ tracks per name (vs.\ $3$) & $-1.55$ / $+0.23$ / $+0.23$ & $0.00$ / $0.99$ / $0.99$ & $6$ adopted ($10$ ties) \\
2 & $3$ / $10$ discovered tracks (vs.\ $0$) & $+0.44$ / $-0.19$ & $0.69$ / $0.40$ & kept incumbent \\
3 & $\tau_w{=}0.03$ / $0.08$ / $0.12$ (vs.\ $0.05$) & $-0.86$ / $-0.59$ / $-1.31$ & $0.01$ / $0.01$ / $0.00$ & worse \\
3 & merge IoU $0.20$ / $0.40$ / $0.50$ (vs.\ $0.30$) & $+0.02$ / $+0.03$ / $+0.02$ & $0.64$ / $0.87$ / $0.72$ & kept incumbent \\
4 & mask erosion $0$ / $2$\,px (vs.\ $1$) & $-0.36$ / $-0.22$ & $0.01$ / $0.09$ & worse \\
4 & min.\ mask area $0$ / $1{,}000$ (vs.\ $250$) & $+0.01$ / $-0.09$ & $0.55$ / $0.24$ & kept (exception) \\
4 & votes to all face vertices (vs.\ nearest) & $-0.39$ & $0.02$ & worse \\
5 & uniform frames in capture order (fix) & $-0.06$ & $0.41$ & adopted (fix) \\
5 & $6$ / $16$ frames (vs.\ $12$) & $-0.10$ / $+0.55$ & $0.36$ / $1.00$ & $16$ adopted \\
5 & no pose seed, $12$ / $16$ frames & $-0.10$ / $+0.04$ & $0.04$ / $0.70$ & removed at $16$ \\
\midrule
$^\dagger$ & cleanup for answers by kind as well & $-0.25$ & $0.10$ & kept incumbent \\
$^\dagger$ & adapter without the placeholder category & $+0.58$ & $0.99$ & adopted \\
$^\dagger$ & no category list in the prompt & -- & -- & design choice \\
\midrule
$^\ddagger$ & radius $r{=}0.05$ / $0.20$\,m (vs.\ $0.10$\,m) & $+0.04$ / $-0.03$ & $0.71$ / $0.33$ & kept incumbent \\
$^\ddagger$ & no component cleanup (vs.\ enumerated) & $-0.30$ & $0.09$ & kept \\
$^\ddagger$ & pointing (vs.\ names-and-flag variant) & $+2.60$ & $1.00$ & adopted \\
$^\ddagger$ & pointing (vs.\ no-point control) & $-0.47$ & $0.12$ & design choice \\
\bottomrule
\end{tabular}
\end{table*}

\section{End-to-End Baseline: Sa2VA}\label{sec:supp:sa2va}

Sa2VA provides an end-to-end alternative to our interface: the language model passes a hidden state to the segmenter instead of names, a mode, and points. The released \texttt{Sa2VA-Qwen3-VL-4B-SAM3}~\cite{sa2va} uses the same two models as our system, so the comparison in \cref{sec:refmesh_results} evaluates how they are coupled. To obtain a strong baseline for this benchmark, we select its frames, checkpoint, and lifting settings on development data. Both configurations are evaluated once on validation, with their masks propagated through every frame of the capture.

\textbf{Zero-shot.}
The released model uses the default \texttt{predict\_forward} configuration: five frames sampled uniformly from our $16$ context frames, with up to $2{,}048$ patches of $28{\times}28$ pixels each. It receives the upstream referring-video prompt (``Please segment $\langle$query$\rangle$.'', or its question form). Configurations are compared on $400$ development queries using J. For each query, this metric pools the intersection and union of the predicted and target masks over the $16$ context frames and every eighth subsequent frame.

The default achieves $9.33$ J and is retained after comparison with the other $14$ settings in the grid ($1$, $3$, $5$, $8$, or $16$ frames at up to $512$, $1{,}024$, or $2{,}048$ patches). None improves J by at least $1.0$ with a scene-bootstrap $95\%$ interval above zero. The released Sa2VA-InternVL3-14B and Sa2VA-26B achieve only $4.32$ and $3.14$ J, respectively.

\textbf{Fine-tuned.}
Fine-tuning starts from the released weights and follows the upstream recipe. LoRA is applied to the LLM (rank $128$, $\alpha{=}256$), while the SAM3 mask decoder and \texttt{[SEG]} projection are also trained. Training uses AdamW with a learning rate of $4{\times}10^{-5}$, weight decay of $0.05$, $5\%$ warmup, a cosine schedule, and an effective batch size of $16$. The mask loss combines binary cross-entropy (weight $2.0$) and Dice loss ($0.5$).

Each of our $50{,}000$ training queries produces two rows of five frames sampled from the uniform $16$-frame grid at a random phase, with up to $2{,}006$ patches per frame. Each frame's target mask is the union of the targets rendered from the mesh using the lifting camera; it is empty when no target is visible. We train three recipes for one epoch each: our rows alone ($14.57$ development J), co-training ($16.21$), and co-training with a presence loss ($17.70$). Co-training adds approximately as many samples from the upstream referring-segmentation datasets (RefCOCO and RefCOCO+~\cite{refcoco}, RefCOCOg, ReVOS, MeViS, and Ref-YTVOS, with the upstream weights) as from our data. The presence loss is a binary cross-entropy loss (weight $1.0$) on SAM3's object-presence score, supervised by whether the frame contains a visible target. The final checkpoint of the best recipe, co-training with the presence loss, is the fine-tuned model.

\textbf{Lifting.}
A query's masks form a single track, which is lifted using the deployed operator and the filters in \cref{tab:supp_params}. For each model, we select $\tau_w\in\{0.05,0.10,0.20,0.30\}$ and whether to retain only the track's largest connected component on the search scenes, using the pooled $\frac12$(A50\,+\,mIoU) score. Both models use $\tau_w{=}0.05$; only the zero-shot model retains the largest connected component. Assembly is unnecessary because a single Sa2VA mask can cover multiple instances.

\textbf{Results and checks.}
Fine-tuning roughly doubles the validation A25, A50, and mIoU scores (\cref{tab:supp_sa2va}) and increases the development score from $10.09$ to $18.16$. The fine-tuned model corresponds to the Sa2VA row in \cref{tab:surprise3d}. Most of its remaining error comes from missed targets. On development frames without a target, it predicts an object mask in $13.7\%$ of frames, compared with $22.7\%$ for the zero-shot model. However, it still misses a visible target in $54.0\%$ of frames containing one, compared with $58.7\%$ for the zero-shot model.

Two checks indicate that fine-tuning worked as intended. First, the model retains its referring-segmentation performance on RefCOCO val~\cite{refcoco} ($10{,}834$ expressions, upstream protocol). It achieves $83.14$ cIoU, compared with $84.17$ for the released model in our environment and $83.7$ on its model card. Second, it fits its training data: on $200$ training rows with their own frames, it achieves $25.02$ J, compared with $17.70$ on development and $10.49$ for the zero-shot model on the same training rows.

All $10{,}181$ validation runs of each model use the selected weights and five frames at the selected resolution. One zero-shot response contains no \texttt{[SEG]} token and is retained as an empty mask.

\begin{table}[ht]
\vspace{-0.5em}
\centering
\caption{\textbf{Sa2VA and our system} (validation split; A25 / A50 / mIoU pooled over $10{,}198$ queries). \emph{Prec.}: percentage of predicted vertices that belong to a target, over nonempty answers. \emph{Rec.}: percentage of target vertices recovered. Both are pooled over the split. \emph{Size}: median ratio of predicted to target vertex counts, over nonempty answers. \emph{Empty}: percentage of queries with an empty answer.}
\label{tab:supp_sa2va}\label{tab:supp_sa2va_checks}
\setlength{\tabcolsep}{3pt}
\resizebox{\columnwidth}{!}{%
\begin{tabular}{@{}lccccc@{}}
\toprule
System & A25 / A50 / mIoU & Prec. & Rec. & Size & Empty \\
\midrule
Sa2VA, zero-shot & 13.72 / 8.07 / 8.89 & 21.42 & 12.88 & 0.82 & 3.83 \\
Sa2VA, fine-tuned & 28.87 / 14.60 / 17.28 & 44.43 & 28.44 & 1.05 & 30.57 \\
Ours & 36.85 / 22.85 / 23.80 & 38.30 & 31.40 & 0.90 & 8.56 \\
\bottomrule
\end{tabular}%
}
\end{table}

\section{Error Analysis}\label{sec:supp:errors}

\Cref{sec:error_decomposition} analyzes the remaining error by replacing one stage's output at a time with its correct output. This appendix details that decomposition (\cref{sec:supp:ladder}) and an attribution that is independent of the order of corrections (\cref{sec:supp:attribution}). Both attribute the largest share of the gap to 2D segmentation. \Cref{sec:supp:taxonomy} instead classifies queries by the stage at which they fail and examines near-miss names. Scores are pooled over the $10{,}198$ validation queries. As in the main text, a predicted name is valid only if it exactly matches a target category name.

\subsection{Oracle Decomposition}\label{sec:supp:ladder}
\textbf{Oracle steps.}
Each step of the decomposition replaces one stage's output with the correct output while retaining all preceding corrections (\cref{tab:oracle_ladder}). The gap is $100$ minus the system's score ($63.15$ at A25, $77.15$ at A50). Each step's share is its gain divided by this gap. This share therefore depends on the order of corrections; \cref{sec:supp:attribution} removes that dependence. Three details help explain the differences in gain:
\begin{itemize}\setlength{\itemsep}{0pt}\setlength{\parsep}{0pt}
\item \textbf{Mode gains little.} The names step retains the predicted mode and points. Most queries whose mode is corrected in the next step were predicted as \textsc{all} and therefore have no points. They consequently still fall back to the largest candidate or to all candidates.
\item \textbf{Points cover nearly every target.} The points step casts the training-target points, which are available for $97.54\%$ of targets in validation \textsc{one} and \textsc{some} queries.
\item \textbf{Selection gains through other names.} When restricted to instances of the correct names, the selection search achieves $51.23$ A25 and $33.88$ A50, only slightly above the result with correct points ($50.65$ A25). Searching the full pool increases these scores to $70.46$ and $50.82$. This pool also includes instances tracked under names predicted by other queries in the scene.
\end{itemize}
Most of the selection step's gain therefore comes from instances tracked under other names. For many queries, an instance overlapping the target is tracked under another name predicted in the scene, but not under the target's own category name.

\textbf{Perfect-mask lifting.}
To evaluate lifting independently of grounding and query composition, we render each of the $3{,}589$ target objects in the $49$ validation scenes in every posed frame using the lifting camera. Each object is then lifted as a single instance with the deployed operator. The rendered masks cover a median of $96.04\%$ of each object's surface. The lifted objects achieve a median vertex IoU of $0.78$, with median coverage of $0.88$ and precision of $0.95$. Of these objects, $95.51\%$ exceed IoU $0.25$, $85.62\%$ exceed $0.50$, and $57$ ($1.59\%$) yield no vertices after lifting.

Given correct masks, the operator thus recovers almost every object at the A25 threshold and most objects at the A50 threshold. Its errors primarily reflect incomplete surface coverage rather than the inclusion of extraneous surface. This explains why lifting accounts for a larger share of the gap at A50 than at A25 (\cref{tab:oracle_ladder}).

\subsection{Order-Free Attribution}\label{sec:supp:attribution}
\begin{table}[ht]
\vspace{-0.5em}
\centering
\caption{\textbf{Order-free attribution} of the gap ($100$ minus the system's score). We report Shapley shares at A25 / A50 (\%) and the range of the A25 share across the $24$ orders. The selection oracle searches only the candidates associated with the predicted names.}
\label{tab:supp_attribution}
\setlength{\tabcolsep}{4pt}
\begin{tabularx}{\linewidth}{@{}Xcc@{}}
\toprule
Oracle & Shapley share & A25 range \\
\midrule
names & 36.99 / 30.81 & 15.08--60.57 \\
mode and points & 5.06 / 4.01 & 0.00--23.34 \\
selection & 7.08 / 5.55 & 0.92--24.84 \\
2D segmentation & 48.09 / 47.60 & 19.22--74.46 \\
lifting (residual) & 2.78 / 12.04 & -- \\
\bottomrule
\end{tabularx}
\end{table}

The decomposition retains the corrections from all preceding steps. When two corrections are complementary, the one applied later receives credit for their joint benefit. The Shapley value~\cite{shapley1953} from cooperative game theory removes this dependence on order. It assigns each player $i$ its marginal gain, $w(\mathcal U\cup\{i\})-w(\mathcal U)$, averaged over the $24$ possible orders of four players. Here, $\mathcal U$ is the set of players preceding $i$, and $w(\mathcal U)$ is the pooled score with the oracles in $\mathcal U$.

The four players correspond to four oracles. \textbf{N} supplies the correct names. \textbf{I} supplies the training rule's mode and a correct point per target. \textbf{S} selects the best subset of candidates associated with the predicted names. Because it selects instances directly, S makes I unnecessary. \textbf{G} supplies a perfect segmenter: every annotated object in the scene becomes an instance of its category. Target objects are lifted from their rendered masks, while other objects use their annotated vertices. Names that match no annotated category retain their SAM3 tracks.

The four Shapley values sum to the gain obtained with all four oracles. \Cref{tab:supp_attribution} expresses each value as a share of the gap and attributes the residual gap under all four oracles to lifting.

The order-free attribution confirms the decomposition. Segmentation accounts for the largest share at both thresholds, $48.09\%$ at A25 and $47.60\%$ at A50, followed by naming. This ranking holds in every one of $10{,}000$ scene-bootstrap resamples.

The two oracles are complementary. On its own, a perfect segmenter adds $12.14$ A25 and $14.58$ A50, reaching $48.99$ and $37.43$, respectively. Correct names alone add $10.18$ A25. Together, however, they add $45.71$ A25: a perfect segmenter cannot recover a target under the wrong name, and a correct name helps only if the segmenter recovers the target. In any given order, the later of these two corrections receives most of the credit for their joint gain. Their individual shares therefore vary widely across orders. Selection accounts for only $7.08\%$, because S searches only the candidates associated with the predicted names, rather than the scene-wide pool used in the decomposition.

\subsection{Outcome Taxonomy and Near-Miss Names}\label{sec:supp:taxonomy}
The decomposition measures the gain from each correction, whereas the taxonomy identifies where each query fails. Every validation query is assigned to the \emph{earliest} failing pipeline stage, so the outcomes partition the split and the \emph{success} rate (IoU $>0.25$) equals A25. A \emph{projection} failure overlaps the targets, but at IoU $\le0.25$. All other failure classes have IoU $0$.

A \emph{naming} failure has no valid predicted name. A \emph{candidate} failure has a valid name but no candidate to assemble. For queries with candidates, a \emph{selection} failure occurs when the selection pool (\cref{sec:supp:ladder}) contains an instance that would score above $0.25$; a \emph{recall} failure occurs when it contains none. Selection failures could therefore be resolved by a better choice among tracked instances using mode and points, whereas recall failures require stronger candidate generation.

\begin{table*}[tb]
\vspace{-0.5em}
\centering
\caption{\textbf{Per-type error breakdown} on the SURPRISE3D validation split ($10{,}198$ queries, $49$ scenes). Each query is assigned to the earliest failing stage (\cref{sec:supp:taxonomy}). The outcomes partition the queries of each type, and the success rate equals that type's A25.}
\label{tab:error_decomposition_pertype}
\setlength{\tabcolsep}{4pt}
\resizebox{\textwidth}{!}{%
\begin{tabular}{lrrrrrrr}
\toprule
Query type & Naming & Candidate & Selection & Recall & Projection & Success & Total \\
\midrule
\multicolumn{8}{c}{\textbf{\textit{Knowledge Reasoning}}} \\
\midrule
Common-sense & 546 (18.84\%) & 92 (3.17\%) & 50 (1.73\%) & 86 (2.97\%) & 1{,}039 (35.85\%) & 1{,}085 (37.44\%) & 2{,}898 \\
Human Intention & 753 (25.93\%) & 114 (3.93\%) & 62 (2.13\%) & 111 (3.82\%) & 709 (24.41\%) & 1{,}155 (39.77\%) & 2{,}904 \\
\midrule
\multicolumn{8}{c}{\textbf{\textit{Spatial Reasoning}}} \\
\midrule
Narrative Perspective & 400 (33.76\%) & 31 (2.62\%) & 94 (7.93\%) & 154 (13.00\%) & 81 (6.84\%) & 425 (35.86\%) & 1{,}185 \\
Parametric Perspective & 646 (33.45\%) & 56 (2.90\%) & 153 (7.92\%) & 248 (12.84\%) & 131 (6.78\%) & 697 (36.10\%) & 1{,}931 \\
Relative Position & 220 (30.14\%) & 28 (3.84\%) & 52 (7.12\%) & 111 (15.21\%) & 56 (7.67\%) & 263 (36.03\%) & 730 \\
Absolute Distance & 84 (15.27\%) & 16 (2.91\%) & 107 (19.45\%) & 175 (31.82\%) & 35 (6.36\%) & 133 (24.18\%) & 550 \\
\midrule
\textbf{Overall} & \textbf{2{,}649 (25.98\%)} & \textbf{337 (3.30\%)} & \textbf{518 (5.08\%)} & \textbf{885 (8.68\%)} & \textbf{2{,}051 (20.11\%)} & \textbf{3{,}758 (36.85\%)} & \textbf{10{,}198} \\
\bottomrule
\end{tabular}%
}
\end{table*}

\textbf{Per-type breakdown.}
The query types fail at different stages (\cref{tab:error_decomposition_pertype}). Failures on the knowledge types most often involve partial answers: projection is the largest failure class for Common-sense and the second largest for Human Intention. Naming failures are most frequent for the perspective and relative-position types, while selection and recall failures are most frequent for Absolute Distance.

The proportion of queries with no valid predicted name is similar for Human Intention ($45.59\%$) and the perspective types ($48.19\%$ and $47.70\%$). Nevertheless, naming failures are less common for Human Intention because misnamed knowledge answers more often overlap a target. These queries are therefore classified as projection failures or successes. Candidate failures are rare across all types and almost always result from an empty SAM3 track for a correctly named category ($331$ of $337$ queries).

\textbf{Near-miss names.}\label{sec:supp:nearmiss}
Most naming failures identify a different object rather than the correct object under another name. Exact matching treats ``office chair'' for the category ``chair'' as a naming failure, just as it does the name of an unrelated object. To distinguish these cases, a lenient matcher compares every predicted name in the $2{,}649$ naming failures ($25.98\%$ of queries) with every target name and retains the closest relation. The relations are equality after singularization ($28$ queries), a spelling variant ($9$), the same head noun ($291$, \eg, ``office chair'' for ``chair''), a WordNet synonym ($81$, \eg, ``trash can'' for ``trash bin''), or a relation within two WordNet hypernym steps ($71$, \eg, ``sink'' for ``washbasin'').

These near misses account for $480$ of the $2{,}649$ naming failures. Renaming the matched name and reassembling the answer converts only $50$ of them into successes, indicating that more lenient name matching would recover few failures. Among the remaining naming failures, $2{,}140$ match no target category under any of these relations, and $29$ contain no name because parsing failed (\cref{sec:supp:grounding_impl}).

\begin{figure*}[!tbp]
\centering
\includegraphics[width=\linewidth]{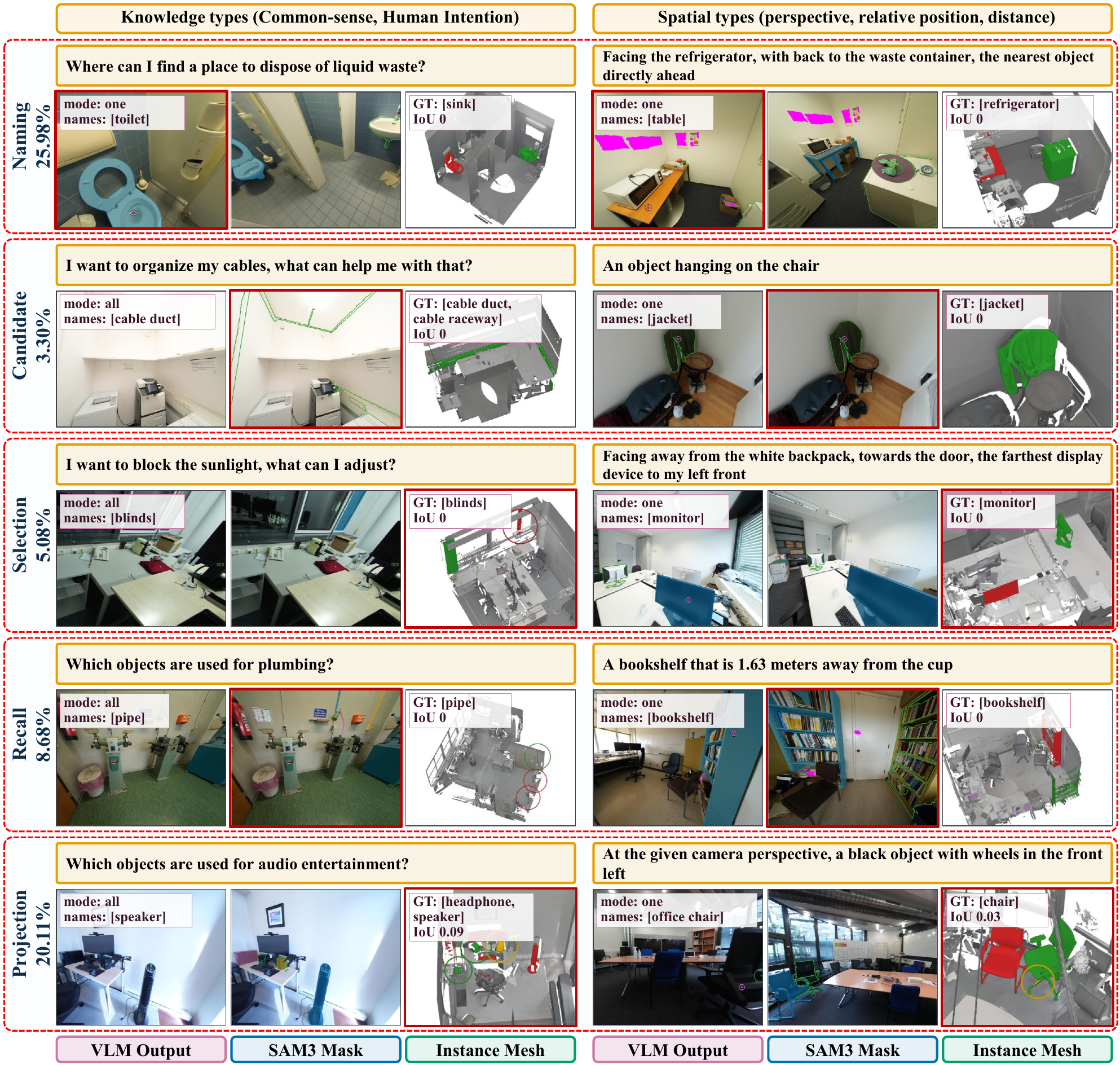}
\caption{Representative failures, one row per failure class of \cref{tab:error_decomposition_pertype} (share of queries at left), with a knowledge-type query on the left and a spatial one on the right. Panels: the VLM's mode, names, and point (magenta ring); SAM3 masks of the answer's tracks, with the ground truth as a green contour; the answer on the mesh with the target names and IoU (red; ground truth green, overlap yellow). Circles mark small regions, and a red frame marks the stage that failed.}
\label{fig:supp_failures}
\end{figure*}

An inexact name does not necessarily prevent successful grounding. The segmenter receives free text, so a name that matches no target category can still recover a target. Indeed, $1{,}006$ queries without a valid name still exceed IoU $0.25$ (\cref{sec:error_decomposition}). \Cref{fig:supp_failures} shows representative failures.

\section{Grounding Stage}\label{sec:supp:ablations}

The grounding model is the only trained component, and its output record of names, a mode, and points forms the interface proposed in the paper. This appendix evaluates each field separately (\cref{sec:supp:setmetrics}) and examines naming beyond the training labels (\cref{sec:supp:names}). It then tests the effect of learning to point and the potential benefit of correct points (\cref{sec:supp:pointing}), before presenting the backbone and scene category-list studies (\cref{sec:supp:backbones,sec:supp:vocab}).

Naming is the weakest field of the record. The mode is usually correct, and its errors seldom affect the answer. Points help when they determine which instances are selected, while learning to predict them has little effect on naming accuracy.

\subsection{Names, Mode, and Points}\label{sec:supp:setmetrics}
\Cref{tab:supp_setmetrics} evaluates the grounding stage separately for each query type. It reports label-set precision, recall, and F1 using exact matches to the valid targets' category names (\cref{sec:metrics}), together with the proportion of exactly correct name sets. Mode accuracy is measured against the three-way mode assigned by the training rule.

Label-set F1 is $48.43$ over all queries and is lowest for the knowledge types; only $36.93\%$ of predicted name sets are exactly correct. The mode is correct for $79.83\%$ of queries assigned \textsc{one}, with the remaining $1{,}151$ predicted as \textsc{all}, and for $96.52\%$ of queries assigned \textsc{all}. In contrast, it is correct for only $0.56\%$ of the $357$ queries assigned \textsc{some}: $321$ are predicted as \textsc{all} and $34$ as \textsc{one}. The model predicts \textsc{some} for only $2$ queries in total. Thus, nine out of ten \textsc{some} queries are answered by kind, returning every instance of the named categories.

\begin{table}[ht]
\vspace{-0.5em}
\centering
\caption{\textbf{Grounding-stage performance} by query type (validation split). P, R, and F1 measure label-set precision, recall, and F1 against valid target names. \emph{Exact}: percentage of predicted name sets that exactly match the target name sets. \emph{Mode}: three-way mode accuracy (\%).}
\label{tab:supp_setmetrics}
\setlength{\tabcolsep}{4pt}
\begin{tabularx}{\linewidth}{@{}Xccccc@{}}
\toprule
Query type & P & R & F1 & Exact & Mode \\
\midrule
Common-sense        & 43.73 & 42.00 & 41.04 & 16.11 & 78.61 \\
Human Intention     & 47.16 & 45.70 & 44.94 & 30.37 & 69.80 \\
Narrative Persp.    & 51.62 & 51.49 & 51.52 & 51.05 & 96.37 \\
Parametric Persp.   & 52.13 & 51.99 & 52.03 & 51.63 & 96.84 \\
Relative Position   & 53.22 & 53.06 & 53.08 & 52.05 & 94.79 \\
Absolute Distance   & 80.91 & 80.00 & 80.30 & 79.09 & 98.00 \\
\midrule
\textbf{Overall} & 49.90 & 48.89 & 48.43 & 36.93 & 83.82 \\
\bottomrule
\end{tabularx}
\end{table}

\textbf{Answer forms.}\label{sec:supp:modes}
Most mode errors do not change the answer. Of the $1{,}151$ \textsc{one} queries predicted as \textsc{all}, $1{,}148$ refer to the only instance of their target category in the scene, so both modes identify the same object. For the $2{,}520$ queries that single out one of several instances, the mode is correct in $2{,}517$ cases. \Cref{tab:supp_modes} reports performance for each answer form. On these one-of-several queries, points improve A25 by $2.82$ over ignoring them ($[1.74, 4.04]$). Mode and points together improve A50 by $8.49$ over always answering \textsc{all} ($[6.49, 10.65]$).

The model does not learn the \textsc{some} answer form. On the $357$ \textsc{some} queries, our answers tie with always answering \textsc{all} (A25 interval $[0.00, 2.81]$, equal A50). Supplying the training rule's mode and a correct point per target improves A50 by $8.40$ on these queries ($[1.05, 17.98]$), equivalent to $0.29$ when pooled over all queries.

\begin{table}[ht]
\vspace{-0.5em}
\centering
\caption{\textbf{Answer forms} assigned by the training rule (validation split, A25 / A50). The \textsc{one} queries are divided according to whether the target is the only instance of its category in the scene. Always \textsc{one} and always \textsc{all} retain our names and tracks (\cref{tab:interface}). \emph{Oracle}: the training rule's mode and a correct point per target, retaining our names.}
\label{tab:supp_modes}
\setlength{\tabcolsep}{3pt}
\resizebox{\columnwidth}{!}{%
\begin{tabular}{lcccc}
\toprule
Form (queries) & Ours & Always \textsc{one} & Always \textsc{all} & Oracle \\
\midrule
\textsc{one}, only instance ($3{,}187$) & 45.65 / 36.21 & 44.56 / 37.31 & 47.54 / 35.49 & 48.16 / 39.88 \\
\textsc{one}, one of several ($2{,}520$) & 24.21 / 20.24 & 21.39 / 18.73 & 24.92 / 11.75 & 33.57 / 26.07 \\
\textsc{some} ($357$) & 26.89 / \phantom{0}5.88 & 15.69 / \phantom{0}4.48 & 26.05 / \phantom{0}5.88 & 29.41 / 14.29 \\
\textsc{all} ($4{,}134$) & 38.63 / 15.60 & 27.82 / \phantom{0}9.97 & 38.95 / 15.67 & 38.95 / 15.67 \\
\bottomrule
\end{tabular}%
}
\end{table}

\textbf{Points.}
A point can select an instance of a named category only if it lands on one of those instances or within $r$ of it (\cref{eq:select}). Of the $4{,}496$ predicted points whose rays hit the mesh, $45.00\%$ land on a target instance of their query. Across the $6{,}064$ queries assigned \textsc{one} or \textsc{some}, points land on $27.79\%$ of the $7{,}036$ target instances.

For $1{,}366$ \textsc{one} answers, the system falls back to the largest candidate (\cref{eq:assemble}). This occurs because the point lies farther than $r$ from every candidate ($1{,}212$ cases), its ray misses the mesh ($152$), or no point is available ($2$). Points therefore change relatively few answers, but improve more than they worsen. Among the $300$ changed answers, $160$ become successes at A25 and $82$ cease to be successes; the corresponding counts at A50 are $100$ and $64$.

\subsection{Names Beyond the Training Labels}\label{sec:supp:names}
\textbf{Names and training labels.}
The model outputs free-text names without access to the scene's category list, so its predictions are not restricted to a predefined vocabulary. In practice, however, it mostly predicts training labels. The $50{,}000$ training examples contain $2{,}612$ distinct labels, and the training and validation scenes are disjoint. Of the $14{,}461$ names predicted on validation, $63.95\%$ appear in the scene's category list, $33.21\%$ are training labels outside that list, and $2.84\%$ belong to neither group. Overall, $96.82\%$ are training labels. Thus, a third of the predicted names refer to categories not annotated in the scene and cannot exactly match a target.

\textbf{Unseen categories.}\label{sec:supp:unseen}
We also examine whether the system can ground categories that it was never trained to name. Of the validation target categories, $114$ are absent from the training labels. For $84$ of these categories, no training label is an inflection or spelling variant. For $20$, no training label even shares the head noun or a WordNet synonym (\eg, pliers, oscilloscope, chessboard, salad spinner; see the matcher in \cref{sec:supp:nearmiss}).

The $198$ queries with a target in these $20$ categories achieve $23.23$ / $8.08$ / $14.61$ (A25 / A50 / mIoU), compared with $38.16$ / $24.28$ / $24.70$ for the $8{,}944$ queries whose target categories are all training labels. The model names an unseen category exactly on $11$ of these queries. The system can therefore ground categories beyond its training labels, but its ability to do so is limited.

\begin{figure*}[!t]
\centering
\includegraphics[width=1\linewidth]{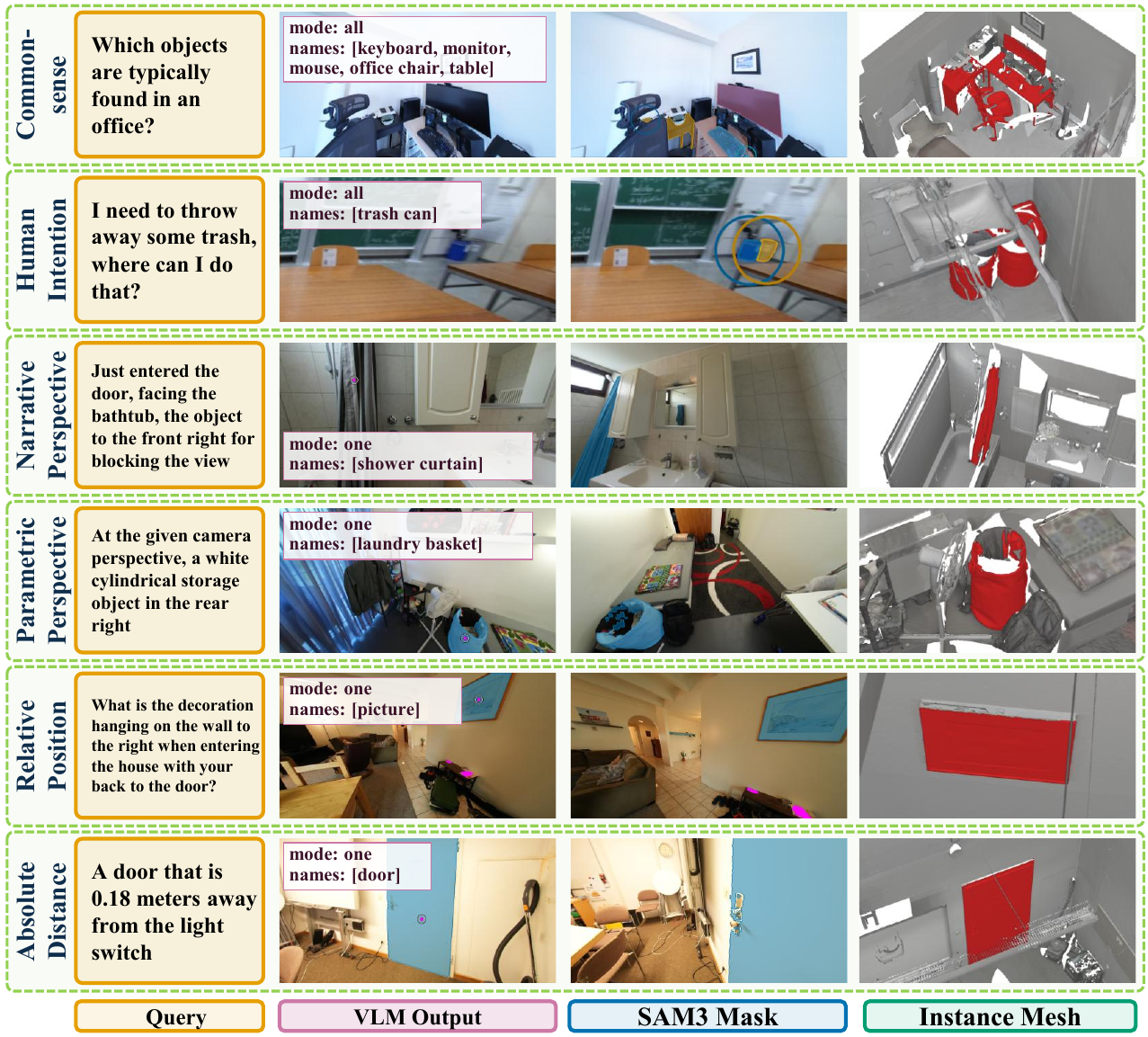}
\caption{Qualitative results, one validation query per query type, each with IoU above $0.50$. Columns: the query (a stated camera pose is elided); the VLM's mode, names, and point (magenta ring; none under \textsc{all}); SAM3 masks of the answer's tracks; the answer on the mesh (red). Circles mark small regions.}
\label{fig:supp_gallery}
\end{figure*}
\subsection{Pointing Controls}\label{sec:supp:pointing}\label{sec:supp:answersize}
\Cref{sec:interface_ablation} finds that using points provides only a small gain over ignoring them. Two questions remain: whether learning to point reduces naming accuracy, and how much better points could improve grounding. A control trained without points addresses the first question (\cref{tab:supp_pointing}), while oracle points address the second.

\begin{table}[ht]
\vspace{-0.5em}
\centering
\caption{\textbf{Pointing and its controls.} Validation scores are pooled over $10{,}198$ queries. $\Delta$: our score minus the corresponding variant's score, measured by $\frac12$(A50\,+\,mIoU) pooled over queries. Differences are reported on validation and on the development search and check scenes, excluding queries with a placeholder target from the development comparisons. $P$ is the paired scene-bootstrap probability that our validation score is higher. When points are ignored, \textsc{one} returns the largest candidate and \textsc{some} returns every candidate.}
\label{tab:supp_pointing}
\setlength{\tabcolsep}{4pt}
\resizebox{\columnwidth}{!}{%
\begin{tabular}{lccc}
\toprule
Variant & A25 / A50 / mIoU & $\Delta$ val ($P$) & $\Delta$ dev, search / check \\
\midrule
\textbf{pointing (ours)} & 36.85 / 22.85 / 23.80 & -- & -- \\
points ignored & 36.09 / 22.49 / 23.33 & $+0.41$ ($1.00$) & $-0.38$ / $-0.23$ \\
no-point control & 36.78 / 23.16 / 23.76 & $-0.14$ ($0.29$) & $-0.47$ / $-0.24$ \\
\bottomrule
\end{tabular}%
}
\end{table}

\textbf{No-point control.}
The control uses the same model and training recipe as our adapter, with the same $16$-frame rows. Its targets contain names and a \textsc{one}/\textsc{all} flag, but no points. As with our adapter, its checkpoint (step $1{,}200$) is selected by development F1. The two models tie on validation.

Learning to point has little effect on naming accuracy. The control achieves a label-set F1 of $48.95$, compared with our $48.43$ on validation, and $49.93$ compared with $48.62$ on the $400$ development queries used for checkpoint selection. When its points are ignored, our adapter scores $0.08$ below the control on the search scenes ($P{=}0.36$).

Points help when they determine the answer. On the $2{,}931$ validation queries whose answers are selected by a point, using points improves the score by $1.43$ over ignoring them while retaining the same names ($P{=}1.00$). This subset is defined by the system's own output. The control scores $1.32$ lower on this subset ($P{=}0.99$), but performs better on the remaining queries.

\textbf{Oracle points.}
Correct points would recover nearly all of the A50 gain obtainable by choosing the best subset of candidates. Holding the names and tracks of the names-and-flag variant fixed gives a baseline of $34.86$ / $21.35$ / $22.45$ (A25 / A50 / mIoU). Supplying the training rule's mode and one oracle point per target raises these scores to $39.39$ / $25.31$ / $25.64$. This recovers $95\%$ of the A50 gain from selecting the best subset of each query's candidates rather than using the correct mode with the largest candidate ($21.95$ to $25.49$). With Gaussian jitter of $50$ pixels per axis, the oracle points retain $79\%$ of their A50 gain.

\subsection{Grounding Backbones}\label{sec:supp:backbones}
The backbone ablation (\cref{sec:backbone_ablation}) varies only the grounding model. Each model uses the deployed adapter's training data, prompt, frames, targets, and recipe (\cref{sec:supp:grounding_impl} and \cref{sec:eval}). LoRA adapters are attached to the language model's attention and MLP projections only. This also applies to InternVL3.5-4B, whose vision tower contains modules with the same names.

Qwen3.5-4B repeats a block of three Gated DeltaNet layers and one attention layer. Its attention adapters therefore attach to $8$ of its $32$ layers, while its MLP adapters attach to all layers. Its thinking mode is disabled during both training and inference. Each context frame uses $1{,}980$ image tokens in the three Qwen3-VL models and Qwen3.5-4B, compared with $1{,}792$ in InternVL3.5-4B under its processor's default tiling.

Checkpoints are selected by the same rule as the deployed adapter: label-set F1 on development queries, with ties broken by loss. The selected steps are $1{,}400$ for Qwen3-VL-2B, $1{,}200$ for Qwen3.5-4B, $1{,}000$ for InternVL3.5-4B, and $1{,}400$ for Qwen3-VL-8B. Every (scene, name) pair predicted by any of these models is tracked once using the deployed SAM3 settings. \Cref{tab:supp_backbones} reports the per-type results.

\begin{table*}[tb]
\vspace{-0.5em}
\centering
\caption{\textbf{Grounding backbones, per query type} (validation split, A25 / A50). Overall scores, pooled over all queries, appear in \cref{tab:backbones}. \emph{Pairs}: distinct (scene, name) pairs requested for SAM3 tracking. \emph{Untracked}: queries with no track for any predicted name (\%). \emph{Dev F1}: label-set F1 of the selected checkpoint on development queries. \emph{s/query}: grounding time per query on one otherwise idle H200 GPU, measured over $201$ validation queries. Each backbone is timed alongside a new timing run of Qwen3-VL-4B. Qwen3.5-4B uses a newer \texttt{transformers} release with linear-attention kernels, so its runtime is not strictly comparable.}
\label{tab:supp_backbones}
\setlength{\tabcolsep}{4pt}
\resizebox{\textwidth}{!}{%
\begin{tabular}{lcccccccccc}
\toprule
Grounding model & Common-sense & Human Int. & Narrative Persp. & Parametric Persp. & Relative Pos. & Absolute Dist. & Pairs & Untracked & Dev F1 & s/query \\
\midrule
Qwen3-VL-2B & 36.89 / 16.60 & 38.67 / 20.49 & 34.51 / 27.85 & 34.75 / 28.38 & 32.19 / 25.21 & 23.82 / 18.36 & 3{,}180 & 8.62 & 47.20 & 3.96 \\
Qwen3-VL-4B (ours) & 37.44 / 16.53 & 39.77 / 21.25 & 35.86 / 29.28 & 36.10 / 29.93 & 36.03 / 28.08 & 24.18 / 18.91 & 3{,}068 & 8.28 & 48.62 & 5.42 \\
Qwen3-VL-8B & 38.34 / 17.18 & 39.77 / 21.69 & 36.88 / 30.38 & 37.65 / 31.54 & 37.81 / 29.73 & 22.91 / 18.18 & 3{,}067 & 8.51 & 49.24 & 6.14 \\
InternVL3.5-4B & 35.54 / 16.80 & 38.29 / 20.76 & 33.59 / 27.34 & 33.82 / 26.83 & 32.33 / 25.89 & 20.91 / 17.09 & 3{,}644 & 9.82 & 47.27 & 3.86 \\
Qwen3.5-4B & 39.20 / 17.98 & 41.49 / 22.49 & 37.89 / 30.89 & 37.29 / 30.30 & 37.95 / 29.18 & 24.73 / 19.82 & 2{,}855 & 8.45 & 50.21 & 4.12 \\
\bottomrule
\end{tabular}%
}
\end{table*}

\subsection{Naming with the Scene Category List}\label{sec:supp:vocab}
The grounding model does not receive the scene's category list $\mathcal{L}_{\mathcal S}$, which contains the category names annotated in the scene, because the system does not assume that such a list is available. This study evaluates the benefit of providing it to the names-and-flag variant. That variant outputs names and a \textsc{one}/\textsc{all} flag, using \textsc{all} for every multi-target query. The study was not repeated with pointing.

The two adapters are trained on the same $50{,}000$ queries, excluding the placeholder category, which is also removed from every category list. Training uses six frames per query in which the targets are visible, while inference uses the $16$ uniform context frames. In the condition with the list, the user turn includes \texttt{ALLOWED\_CLASSES:\,[\dots]} after the query. Each predicted label is then matched to $\mathcal{L}_{\mathcal S}$: first by exact match, then by plural or singular form, and finally by the closest entry with a string-similarity ratio of at least $0.86$. Labels without a match are discarded.

\textbf{Accuracy.}
Providing the list improves overall accuracy, with gains of $1.34$ A25, $1.38$ A50, and $1.02$ mIoU ($22.45$ to $23.47$). The corresponding paired scene-bootstrap $95\%$ intervals are $[0.22, 2.48]$, $[0.57, 2.23]$, and $[0.45, 1.58]$. These gains require access to the scene's annotated category list at inference, which the system does not assume. The improvements occur in the knowledge types, while accuracy decreases for three of the four spatial types (\cref{tab:supp_vocab}), most strongly for Relative Position.

\begin{table}[ht]
\vspace{-0.5em}
\centering
\caption{\textbf{Naming with the scene category list}, evaluated with the names-and-flag variant (no points; validation split; A25 / A50). Both adapters use the same training recipe and queries, differing only in whether the prompt includes the list. Tracking, lifting, and assembly remain unchanged. Overall scores are pooled over all queries.}
\label{tab:supp_vocab}\label{tab:supp_vocab_pertype}
\setlength{\tabcolsep}{4pt}
\begin{tabularx}{\linewidth}{Xcc}
\toprule
Query type & without $\mathcal{L}_{\mathcal S}$ & with $\mathcal{L}_{\mathcal S}$ \\
\midrule
Common-sense        & 35.16 / 15.42 & 40.51 / 18.84 \\
Human Intention     & 39.33 / 19.97 & 41.43 / 23.21 \\
Narrative Persp.    & 32.66 / 27.09 & 31.31 / 26.67 \\
Parametric Persp.   & 32.88 / 27.60 & 31.18 / 26.31 \\
Relative Position   & 34.25 / 26.71 & 30.14 / 23.42 \\
Absolute Distance   & 22.18 / 18.36 & 22.18 / 18.73 \\
\midrule
\textbf{Overall}    & 34.86 / 21.35 & 36.20 / 22.73 \\
\bottomrule
\end{tabularx}
\end{table}

\begin{table}[!tb]
\vspace{-0.5em}
\centering
\caption{\textbf{Grounded-SAM2 box threshold}, evaluated on $120$ (scene, name) pairs from three development scenes using predictions from the adapter used in the development search (\cref{sec:supp:cv}). \emph{Seeded}: percentage of pairs for which the probe finds a seed frame. A25, A50, and mIoU are pooled over $609$ queries.}
\label{tab:supp_segmenter_theta}
\setlength{\tabcolsep}{5pt}
\begin{tabularx}{\linewidth}{Xcc}
\toprule
Box threshold & Seeded & A25 / A50 / mIoU \\
\midrule
0.25 & 98.33 & 20.20 / 11.49 / 12.17 \\
0.30 & 97.50 & 22.33 / 12.81 / 13.70 \\
0.35 & 95.83 & 27.26 / 17.41 / 16.57 \\
0.40 & 92.50 & 25.29 / 15.60 / 15.60 \\
0.45 & 89.17 & 25.94 / 15.93 / 15.99 \\
0.50 (used) & 80.00 & 32.68 / 19.87 / 19.82 \\
0.55 & 75.83 & 30.05 / 19.54 / 18.48 \\
0.60 & 65.83 & 27.75 / 17.57 / 17.01 \\
0.65 & 51.67 & 26.27 / 15.76 / 16.87 \\
0.70 & 41.67 & 21.67 / 15.44 / 14.08 \\
\midrule
SAM3 (deployed) & 80.83 & 51.23 / 35.96 / 32.34 \\
\bottomrule
\end{tabularx}
\end{table}

\section{Segmentation Model}\label{sec:supp:segmenter}

\Cref{sec:segmenter_ablation} replaces SAM3 with Grounded-SAM2~\cite{groundedsam} to test whether system accuracy follows segmenter accuracy. To isolate this effect, we configure the replacement as carefully as SAM3. Below, we describe its configuration and the selection of its box threshold on development scenes. We also test whether the lower accuracy could be explained by a difference in confidence-score scale.

\textbf{Configuration.}
Grounded-SAM2 pairs the base Grounding DINO model~\cite{groundingdino} with SAM2.1~\cite{sam2} (Hiera-L, in bfloat16). On a seed frame, the detector receives the predicted name followed by a period. Boxes above the box threshold undergo class-agnostic non-maximum suppression at IoU $0.50$. At most $10$ boxes are retained and passed together to the tracker. Each object's box score remains constant throughout its track, as does SAM3's mask score. All other settings remain as deployed.

\textbf{Box threshold.}
The box threshold determines which boxes become tracks and, through the probe, which frame is selected as the seed for each name. We therefore evaluate the full pipeline for each threshold on three development scenes (\cref{tab:supp_segmenter_theta}). Low thresholds admit boxes on large surfaces under incorrect names, such as a door detected as \texttt{monitor}. The probe tends to favor these detections because large surfaces remain tracked for longer. High thresholds, in contrast, leave some pairs without a seed. A threshold of $0.50$ achieves the highest score on all three metrics.

\textbf{Score scale.}
Weighted pooling sums the confidence scores of individual votes, and Grounding DINO's box scores are lower than SAM3's scores. At the selected threshold, tracks used on the development scenes have a median score of $0.58$, compared with $0.75$ for SAM3. Scaling $\tau_w$ by the ratio of these medians gives $0.039$. With this threshold, the validation scores are $27.07$ / $16.61$ / $17.46$ (A25 / A50 / mIoU), compared with $26.92$ / $16.71$ / $17.41$ at the deployed $\tau_w$. Rescaling therefore does not close the validation gap to SAM3.

\section{Qualitative Results}\label{sec:supp:gallery}

\Cref{fig:supp_gallery} presents representative results across the six query types. Each example traces a name-free query through the predicted names, mode, and points, the tracked candidates, and the answer assembled by \cref{eq:assemble}.

\end{document}